\documentclass[10pt,twocolumn,letterpaper]{article}

\usepackage[pagenumbers]{cvpr} % To force page numbers, e.g. for an arXiv version

\usepackage{multirow}
\usepackage{booktabs} 
\usepackage{amsmath,amssymb}  
\usepackage{graphicx}
\usepackage{cuted}
\usepackage{capt-of}
\usepackage{algorithm}
\usepackage{algpseudocode}
\usepackage{etoc}
\usepackage{gensymb}
\usepackage{makecell}
\usepackage{dsfont}
\usepackage[accsupp]{axessibility}
\renewcommand{\paragraph}[1]{\vspace{.5em}\noindent\textbf{#1.}}

\usepackage{xspace}
\newcommand{\ours}{DexIC\xspace}

\definecolor{cvprblue}{rgb}{0.21,0.49,0.74}
\usepackage[pagebackref,breaklinks,colorlinks,allcolors=cvprblue]{hyperref}

\def\confName{CVPR}
\def\confYear{2027}

\title{\ours: Dexterous Humanoid Agile Object Interaction Control and Skill Composition via World Models}

\author{%
Dongting Li\textsuperscript{1,2},\enspace
Shilong Tao\textsuperscript{1,3},\enspace
Tianyi Zhang\textsuperscript{1,4},\enspace
Jie Hu\textsuperscript{1},\enspace
Zipeng Ye\textsuperscript{1}\thanks{Corresponding author.},\enspace
Yuchen Xie\textsuperscript{1}\\[3pt]
\normalsize
\textsuperscript{1}Meituan\quad
\textsuperscript{2}Tsinghua University\quad
\textsuperscript{3}Peking University\quad
\textsuperscript{4}Beijing University of Technology\\[3pt]
{\small\url{https://ldt29.github.io/DexIC/}}
}

\makeatletter
\patchcmd{\@maketitle}{\vskip .5em \vspace*{12pt}}{}{}{}
\makeatother

\begin{document}
\maketitle
% \begin{strip}\centering
% \vspace{-4.5em}
% \includegraphics[width=\textwidth]{fig/teasernew2.pdf}
% \captionof{figure}{\ours is a \textit{versatile generative controller} instantiated as a goal-conditioned policy that controls a simulated humanoid to follow goal guidance and interact with objects in a physics-based simulator. Three core, composable capabilities enable pursuing (\textbf{I}) long-horizon snapshot goals, (\textbf{II}) trajectory goals, and (\textbf{III}) contact goals (\textit{Top}). \textcolor[rgb]{0.85,0.7,0.0}{\textit{Yellow}}, \textcolor[rgb]{0.0,0.2,0.6}{\textit{blue}}, and \textcolor[rgb]{0.7,0.0,0.0}{\textit{red}} dots respectively denote \textcolor[rgb]{0.85,0.7,0.0}{\textit{human}}, \textcolor[rgb]{0.0,0.2,0.6}{\textit{object}}, and \textcolor[rgb]{0.7,0.0,0.0}{\textit{contact}} goals. It demonstrates failure recovery (\textit{Bottom Left}) from unsuccessful grasps. \ours enables steering control from a human operator and can be applied to humanoid robot embodiments (\textit{Bottom Right}). More demo videos are provided in the \href{https://sirui-xu.github.io/InterPrior}{webpage}.
% \label{fig:teaser}}
% % \vspace{1em}
% \end{strip}
% \etocdepthtag.toc{mtchapter}
\begin{strip}
\centering
\includegraphics[width=0.97\textwidth]{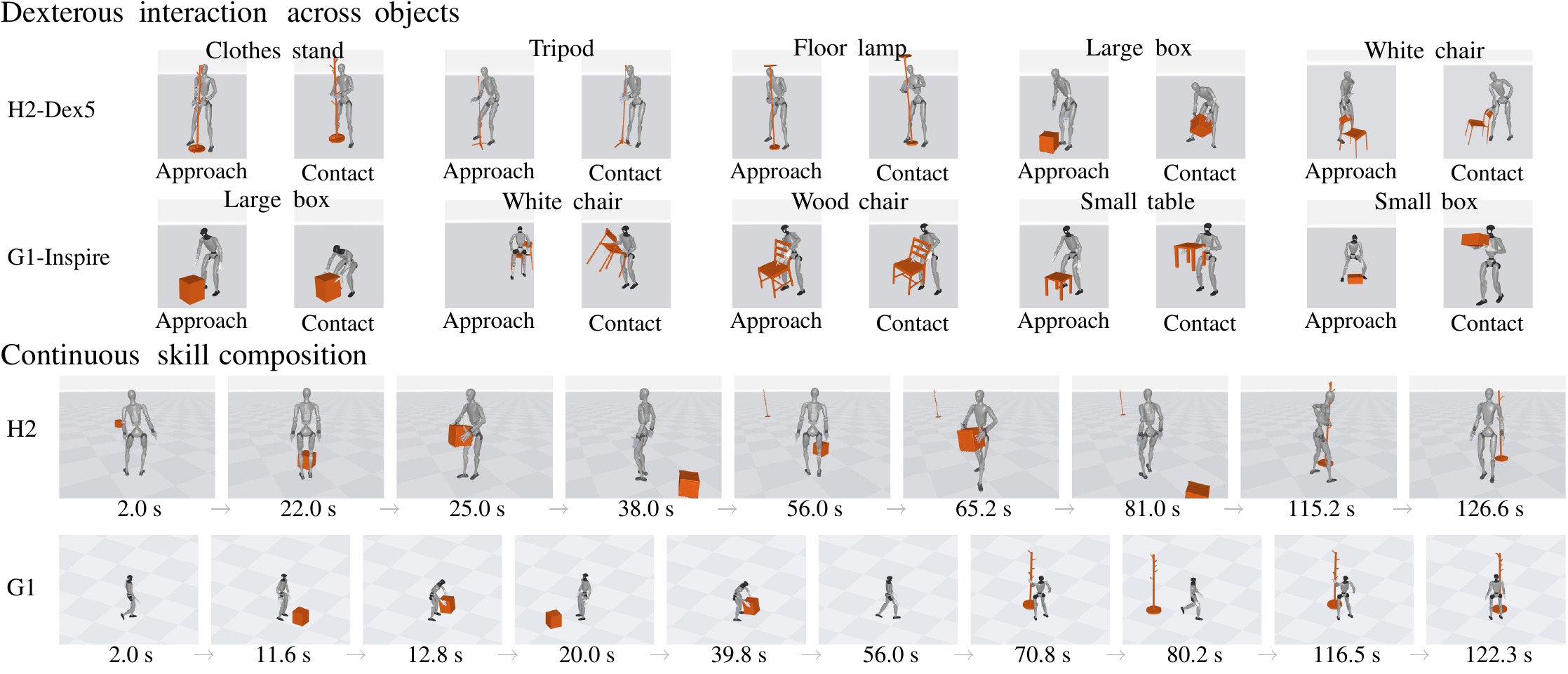}
\captionof{figure}{\textbf{Overview of \ours.} \textbf{Top:} Zero-force approach and verified physical contact across diverse objects on H2-Dex5 and G1-Inspire. \textbf{Bottom:} Reset-free, long-horizon multi-object skill composition on H2 (126.6\,s) and G1 (122.3\,s) via automatic cyclic locomotion retrieval.}
\label{fig:overview}
\end{strip}
% \vspace{-10pt}

\begin{abstract}
Humanoid object interaction demands tightly coupled control of whole-body balance, articulated fingers, and object dynamics alongside consistent inter-skill transitions. We present \textbf{\ours}, a unified framework combining differentiable robot--finger--object world-model control with statically checked, LLM-authored skill composition. Our transition model jointly predicts coupled robot, finger, and object states, optimizing policies via shared forward kinematics and contact-aware proximity and thumb--finger opposition objectives. For reset-free long-horizon execution, we introduce a verified skill registry, a 50\,Hz state-preserving executor with stage-boundary feedback, and automatic $\mathrm{SE}(2)$ cyclic locomotion retrieval with seam blending. Trained on 4,881 curated interaction trajectories across eight categories, \ours outperforms model-free PPO under matched budgets, boosts held-out multi-finger lift completion from 21.9\% to 87.5\% via contact objectives, and solves 3--10\,m multi-object rearrangement where finite-horizon controllers fail. Finally, physical humanoid deployment achieves successful multi-stage lift-and-place trials on a box.
\end{abstract}    
\section{Introduction}
\label{sec:intro}

Humanoid object interaction couples whole-body balance, articulated fingers, and the motion of an independent object~\cite{sferrazza2024humanoidbench}. Small errors in wrist placement, finger configuration, or support height can prevent executing a retargeted interaction. Beyond isolated skills, longer tasks require terminating one interaction, traversing extended distances to the next object, and entering its skill directly from the preceding terminal state (Fig.~\ref{fig:overview}).

Physics-based imitation learns motion skills from demonstrations~\cite{peng2018deepmimic,peng2021amp,tessler2024maskedmimic}, while humanoid systems adapt these skills to physical robot embodiments~\cite{Fu2024HumanPlusHS,He2024OmniH2OUA,he2024hover}. PhysHOI and InterMimic introduce independent object dynamics into imitation learning~\cite{wang2023physhoi,xu2025intermimic}; HOI-Retarget and Weave further address contact-aware references and articulated-hand tracking~\cite{shin2026hoiretarget,cao2026weave}. While these references initialize control, plausible kinematics establish neither physical contact stability nor end-to-end task completion.

We first address joint robot--object--finger interaction tracking. SuperMimic optimizes whole-body tracking through a differentiable world model~\cite{liao2026supermimic}. We extend this formulation to jointly predict the humanoid floating base, body joints, articulated fingers, and object state. Shared forward kinematics connects predicted states to exact geometric interaction objectives, allowing tracking and contact-aware rewards to optimize a reference-conditioned policy through short imagined rollouts. Contact objectives encourage surface proximity and thumb--finger opposition, while physical rollouts evaluate achieved interaction completion.

We next address agent-based composition of verified skills beyond finite walking references. Rather than training monolithic multi-stage policies, GPT generates bounded planning code against a registry of supported controllers, entry preconditions, validators, and reference endpoints. A numerical executor statically checks and runs the program at 50\,Hz in one continuous physical scene without intermediate resets, using stage-boundary state and validator feedback to adjust subsequent calls. To traverse arbitrary inter-object distances, automatic retrieval of phase-compatible cyclic reference segments supplies continued empty-hand locomotion via accumulated planar transforms and seam blending, keeping high-level task logic decoupled from motor execution.

We evaluate \ours on H2-Dex5 and G1-Inspire across isolated interactions and long-horizon rearrangement tasks. In a matched G1 comparison, our world-model tracker achieves $34/40$ fixed-start and $93/120$ reference-state initialization (RSI) training completions (versus $0/40$ and $13/120$ for PPO), as well as $6/10$ fixed-start and $23/30$ RSI held-out completions (versus $0/10$ and $0/30$ for PPO). Incorporating contact objectives boosts H2 clothes-stand lift completion from $39/128$ to $102/128$ on training clips and from $7/32$ to $28/32$ on held-out clips across four seeds. For long-horizon composition, cyclic locomotion extends frozen controllers over extended horizons, enabling both GPT-authored plans and fixed-order baselines to complete distant multi-object tasks where finite-horizon short walks fail completely ($0/10$ across all four distant layouts). Notably, GPT synthesizes executable, verifiable plans directly from task descriptions without hand-written skill orders.

Our main contributions are summarized as follows:
\begin{itemize}
    \item \textbf{Joint Differentiable Interaction Tracking:} We extend SuperMimic~\cite{liao2026supermimic} to coupled whole-body, articulated-finger, and object dynamics, optimizing policies via shared forward kinematics with proximity and thumb--finger opposition objectives.
    \item \textbf{Verifiable Skill Composition and Cyclic Continuation:} We introduce a statically checked skill registry and a 50\,Hz state-preserving executor coupled with automatic $SE(2)$ cyclic locomotion retrieval to execute reset-free multi-object tasks.
    \item \textbf{Multi-Tiered Physical Evaluation:} We systematically separate operational interaction completion, long-horizon task composition, and 200\,Hz physical grasp certification (including per-frame bimanual contact analysis in Supp.\ Fig.~\ref{fig:h2_floorlamp_suppl}) across G1-Inspire and H2-Dex5.
\end{itemize}
\section{Related Work}
\label{sec:related}

\paragraph{Whole-body motion imitation and dexterous manipulation}
Physics-based character animation learns agile skills from motion examples via reinforcement learning~\cite{peng2018deepmimic} and adversarial motion priors~\cite{peng2021amp}, scaling to large motion corpora~\cite{luo2023phc} and flexible motion inpainting~\cite{tessler2024maskedmimic}. Extending these principles to physical humanoids, HumanPlus, OmniH2O, and HOVER bridge human motion with whole-body robot controllers~\cite{Fu2024HumanPlusHS,He2024OmniH2OUA,he2024hover}, while H2O and ExBody2 advance real-time teleoperation and expressive whole-body tracking~\cite{he2024h2o,ji2024exbody2}. In parallel, multi-finger manipulation has been widely studied using human video transfer~\cite{qin2022dexmv}, synthetic grasp datasets~\cite{wang2023dexgraspnet}, geometric curricula~\cite{xu2023unidexgrasp,wan2023unidexgrasppp}, point-cloud policies~\cite{qin2023dexpoint}, and bimanual articulation synthesis~\cite{zhang2024artigrasp}. Unlike methods addressing free-space whole-body tracking or fixed-base grasping in isolation, \ours jointly optimizes articulated finger opposition and floating-base balance during dynamic object interaction.

\paragraph{Human--object interaction and world-model control}
Large-scale datasets such as OMOMO~\cite{li2023object}and InterAct~\cite{xu2025interact} capture rich whole-body and bimanual interactions, driving kinematic synthesis under object, text, contact, and waypoint conditioning~\cite{li2023object,xu2023interdiff,li2024chois}. To enforce physical plausibility, PhysHOI~\cite{wang2023physhoi} and InterMimic~\cite{xu2025intermimic} learn physics-based interaction controllers, while HOI-Retarget~\cite{shin2026hoiretarget}, Weave~\cite{cao2026weave}, and InterMimicGen~\cite{zhang2026intermimicgen} incorporate contact-aware retargeting and self-evolving references. Meanwhile, learned world models enable sample-efficient control via latent imagination and short-horizon planning~\cite{hafner2021dreamerv2,hafner2023mastering,hansen2024tdmpc2}. SuperMimic~\cite{liao2026supermimic} leverages differentiable dynamics for whole-body tracking, whereas HAIC~\cite{li2026haic} and VAIC~\cite{li2026vaic} predict object dynamics via occupancy or decoupled commands. \ours refines retargeted interaction references and trains policies through a learned transition model that jointly predicts robot, finger, and object states, evaluating exact surface geometry via forward kinematics.

\paragraph{Embodied skill composition}
Language models can sequence robotic primitives via affordance grounding~\cite{ahn2022saycan}, programmatic policies~\cite{liang2022codeaspolicies,singh2023progprompt}, closed-loop execution feedback~\cite{huang2023innermonologue}, 3D value maps~\cite{huang2023voxposer}, and sequence feasibility checks~\cite{lin2023text2motion}. For floating-base humanoids, however, invoking downstream manipulation policies requires strict physical state compatibility. \ours enforces this by pairing a statically checked skill registry and a reset-free 50\,Hz executor with stage-boundary feedback and automatic cyclic locomotion retrieval, ensuring physically consistent transitions across distant objects.
\section{Method}
\label{sec:method}

\begin{figure*}[t]
\centering
\includegraphics[width=\textwidth]{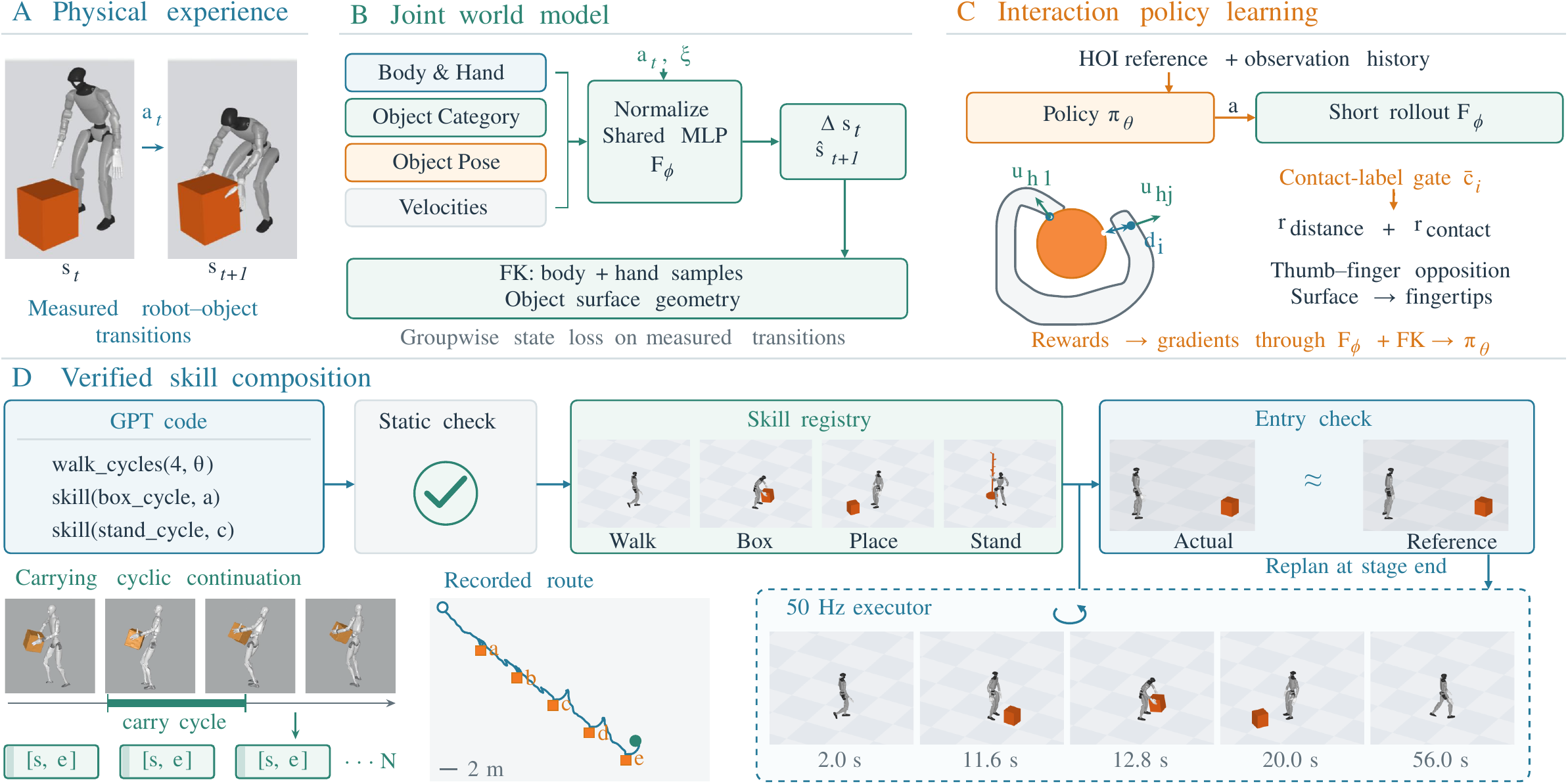}
\caption{\textbf{Joint interaction learning and executable skill composition.} \textbf{(A)} Simulator transitions train \textbf{(B)} a grouped differentiable world model $F_\phi$ coupled with exact forward kinematics (FK) and object surface geometry. \textbf{(C)} Contact-gated proximity and thumb--finger opposition objectives supplement tracking; imagined rollouts backpropagate gradients through dynamics and FK to policy $\pi_\theta$. \textbf{(D)} Statically checked code, entry checks, and stage-boundary feedback compose skills at 50\,Hz without resets, using $\mathrm{SE}(2)$ cyclic continuation and seam blending for long-distance traversal.}
\label{fig:skills}
\end{figure*}

\subsection{Problem Formulation}
We consider a humanoid robot with articulated multi-finger hands interacting with a rigid object. At timestep $t$, the coupled physical state is
\begin{equation}
 s_t=(x_t^r,q_t^b,\dot q_t^b,q_t^f,\dot q_t^f,q_t^c,\dot q_t^c,x_t^o),
\end{equation}
where $x^r=(p^r,R^r,v^r,\omega^r)$ denotes the floating-base state, $q^b$ denotes body joints, $q^f$ active finger joints, $q^c$ mechanically coupled finger joints, and $x^o=(p^o,R^o,v^o,\omega^o)$ the 6-DoF object state. Coupled joints follow the hand's specified mechanical linkage during action decoding. The policy outputs target positions for body and active finger joints, while object motion arises from simulated physical contact.

A reference trajectory $\mathcal M=\{\bar s_t,\bar c_t\}_{t=0}^{T}$ specifies robot and object motion alongside binary contact annotations $\bar c_t$. The reference-conditioned policy $a_t=\pi_\theta(o_{t-H+1:t},g_t,c_o)$ runs at 50\,Hz, taking an observation history of robot proprioception, object-relative pose, and finger states, together with a future reference goal $g_t$ and optional category code $c_o$. Our objective is to execute agile interactions while maintaining whole-body balance and to expose the resulting controllers as callable primitives for long-horizon tasks.

\subsection{Preparing Interaction References}
\label{sec:data}
To construct physically trackable interaction references from retargeted demonstrations, we design a five-stage data curation and kinematic refinement pipeline (Table~\ref{tab:data_funnel}):
\begin{enumerate}
    \item \emph{Source quality control.} We import raw HOI-Retarget outputs~\cite{shin2026hoiretarget} and retain sequences passing upstream kinematic quality checks.
    \item \emph{Interaction filtering.} We exclude cooperative multi-person clips and retain ground-start interactions whose initial lowest transformed object-mesh vertex lies within 0.20\,m of the floor.
    \item \emph{Scene and support construction.} For each clip, we build the object collision asset and support scene, rejecting sequences whose collision geometry fails convex-decomposition checks, whose object fails to settle on its support, or whose robot pose penetrates the support.
    \item \emph{Approach and height correction.} We synthesize a walking approach prefix aligned with the interaction's horizontal entry pose and heading, and apply constant vertical offsets to the robot feet and the object mesh.
    \item \emph{Hand refinement and resampling.} A two-stage optimization at 30\,Hz first aligns the arms and palms toward annotated contact regions and then fits the five fingers to the object surface under joint limits and passive couplings. Finally, Savitzky--Golay-smoothed arm offsets and low-pass-filtered finger angles are resampled to 50\,Hz with recomputed velocities (see Supp.\ Sec.~\ref{supp:data} for dataset statistics and refinement diagnostics).
\end{enumerate}

\begin{table}[t]
\centering
\caption{\textbf{Interaction reference curation funnel.} Clip counts retained after each processing stage across the full dataset.}
\label{tab:data_funnel}
\scriptsize
\setlength{\tabcolsep}{5pt}
\begin{tabular}{lc}
\toprule
Processing Stage & Retained Clips \\
\midrule
Raw HOI-Retarget clips & 6,952 \\
Pass upstream source quality control & 6,386 \\
After multi-person and ground-start ($z_0 \le 0.20$\,m) filters & 6,070 \\
\textbf{Scene/support built and physically usable} & \textbf{4,881} \\
\bottomrule
\end{tabular}
\end{table}
% \vspace{-10pt}

\subsection{Differentiable Robot--Object Dynamics}
\label{sec:world}
We extend the differentiable tracking formulation of SuperMimic~\cite{liao2026supermimic} to model coupled robot--finger--object dynamics (Fig.~\ref{fig:skills}B). The learned transition model is
\begin{equation}
 \hat s_{t+1}=F_\phi(s_t,a_t,\xi),
\end{equation}
where $\xi$ denotes simulator context, and the multi-category variant additionally receives $c_o$. Robot features are expressed in heading- or body-relative coordinates, while object features are represented relative to the robot base. A normalized multilayer perceptron (MLP) predicts state increments covering root motion, body and finger joint positions and velocities, and object pose and velocities. Root rotations are integrated on $\mathrm{SO}(3)$, and the object quaternion is renormalized after each update so that both object orientation and translation are explicitly predicted.

We train $F_\phi$ on simulator rollouts by minimizing a normalized groupwise prediction loss over short horizons $K$:
\begin{equation}
 \mathcal L_{\mathrm{wm}}=
 \sum_{k=1}^{K}\sum_{g\in\mathcal G}
 \lambda_g\left\|N_g\!\left(e_g(\hat s_{t+k},s_{t+k})\right)\right\|^2,
 \label{eq:model}
\end{equation}
where $\mathcal G$ partitions the state into root, body, finger, and object groups, $N_g$ normalizes per-group feature scales, and $e_g$ computes manifold-appropriate errors.

\paragraph{Object-category context}
For multi-category policies, a fixed one-hot code $c_o$ identifies the known semantic object category. We append $c_o$ after continuous-feature normalization in the world model and policy, preserving the category mapping across replay entries and imagined rollouts independently of specific mesh assets or clip identities.

\paragraph{Kinematics as the geometry interface}
Differentiable forward kinematics reconstructs 3D body and hand geometry from predicted root and joint states using the simulator's exact joint ordering and passive couplings. This kinematic bridge allows geometric interaction gradients to flow directly to the intended body and finger actions, without requiring the world model to predict dense 3D occupancy grids.

\subsection{Learning with Interaction Objectives}
\label{sec:reward}
We optimize policy $\pi_\theta$ over short imagined rollouts by maximizing the composite reward
\begin{equation}
 \begin{aligned}
 r_t={}&r_{\mathrm{body}}+w_o r_{\mathrm{object}}+w_d r_{\mathrm{distance}}\\
      &+w_c r_{\mathrm{contact}}-w_a\|a_t-a_{t-1}\|^2
       -w_l\ell_{\mathrm{limit}},
 \end{aligned}
 \label{eq:reward}
\end{equation}
where $r_{\mathrm{body}}$ tracks reference link poses, velocities, and root motion, and $r_{\mathrm{object}}$ tracks both object translation and orientation:
\begin{equation}
 r_{\mathrm{object}}=
 \exp\!\left(-\frac{\|p^o-\bar p^o\|^2}{\sigma_p^2}\right)+
 \exp\!\left(-\frac{d_R(R^o,\bar R^o)^2}{\sigma_R^2}\right),
\end{equation}
with $d_R$ denoting the geodesic rotation angle on $\mathrm{SO}(3)$.

\paragraph{Distance and contact structure}
For an annotated body or hand group $i$ with surface sample points $\mathcal P_i(s)$ and object surface $\mathcal S_o(s)$, we compute minimum proximity
\begin{equation}
 d_i(s)=\min_{u\in\mathcal P_i(s),v\in\mathcal S_o(s)}\|u-v\|.
\end{equation}
Binary contact labels $\bar c_t$ gate the corresponding proximity terms across foot--object, palm--object, and finger--object sample groups. During labeled hand contact, a thumb--finger opposition term $r_{\mathrm{contact}}$ rewards antipodal alignment between surface-to-thumb and surface-to-fingertip vectors, encouraging enveloping multi-finger contact during policy optimization.

\paragraph{Gradient-based policy optimization}
Differentiating through $F_\phi$ and forward kinematics over imagined horizon $L$ yields the short-horizon objective
\begin{equation}
 J(\theta)=\mathbb E\!\left[\sum_{k=0}^{L-1}\gamma^k A_k
 r(\hat s_{t+k},a_{t+k})+\gamma^L A_L V_\psi(\hat s_{t+L})\right],
\end{equation}
where $A_k$ accumulates smooth survival probabilities matching simulator early-termination thresholds and $V_\psi$ is a terminal value critic~\cite{xu2022shac}. Training alternates between simulator data collection, world-model fitting, and imagined rollout optimization.

\subsection{Agent-Based Skill Composition}
\label{sec:skills}
A verified skill registry exposes trained controllers through a unified interface. Each entry binds a policy checkpoint, target object category and physical instance, reference trajectory and endpoint, observation builder, action decoder, entry precondition, completion validator, and failure monitor across four canonical stages: \texttt{approach}, \texttt{interaction}, \texttt{release}, and \texttt{departure}.

\paragraph{GPT-authored planning code}
Before execution, GPT receives a task description, the measured initial scene state, and the skill registry, generating a bounded Python generator script that invokes only registered interfaces. A static analyzer validates syntax, allowed API calls, bounded iteration, category bindings, and registered endpoints—rejecting arbitrary imports, reflection, external I/O, or unsupported skills. Physics pauses during planning and then advances continuously at 50\,Hz under the numerical executor, keeping LLM inference outside the real-time control loop.

\paragraph{Stage-boundary feedback and replanning}
At stable stage boundaries, the generator receives local validator feedback and queries measured scene geometry through registered APIs to adjust remaining calls within its allowed branches (e.g., recomputing locomotion cycle counts and headings for distant targets, which are shared identically with the fixed-order baseline). All boundary adjustments execute locally without additional online LLM queries.

\paragraph{Numerical execution and handoffs}
Entry checks verify compatibility in planar position, heading, velocity, posture, and object configuration prior to skill activation. During skill transitions, the executor installs the incoming policy's observation history, action decoder, and gains while applying actuator-target interpolation to smooth torque transitions. Crucially, robot and object physical states persist across all stages without intermediate resets or pose overrides. Completion validates reference progress alongside object displacement and hand contact; placement additionally verifies object settling, hand clearance, and stability of previously placed objects.

\subsection{Automatic Cycle Retrieval and Continuation}
\label{sec:cyclic}
Inspired by motion matching and phase-based locomotion representations~\cite{kovar2002motiongraphs,holden2020learnedmm,holden2017pfnn,starke2022deepphase}, we automatically extract repeatable gait segments from finite walking references to traverse arbitrary inter-object distances while keeping the locomotion controller frozen. Candidate intervals $[s,e]$ are selected by matching contact-phase windows, endpoint joint configurations and velocities, root height and tilt, heading-aligned velocities, and foot clearance, requiring both left and right touchdown events within the period.

\paragraph{Accumulating planar motion}
Let $G_s,G_e\in\mathrm{SE}(2)$ denote the planar root poses at the interval boundaries, defining the single-cycle planar transform $D=G_eG_s^{-1}$. For source phase $u\in(s,e]$ in repetition $k$, the continued planar root pose is
\begin{equation}
 \widetilde G_{k,u}=D^kG_u.
 \label{eq:cycle}
\end{equation}
The same horizontal translation and yaw act on any paired object reference, while height, roll, and pitch remain periodic without drift. Omitting duplicate boundary frames preserves a continuous reference clock.

\paragraph{Seam blending and execution}
Over a fixed transition window, a cubic Hermite offset matches the incoming endpoint pose and velocity and fades smoothly into the retrieved cycle, with velocities recomputed via rotation differences on $\mathrm{SO}(3)$. A rolling lookahead buffer supplies future targets without altering physical simulator state. G1 tracks the full continued joint reference directly, whereas H2 converts the continued planar trajectory into root velocity and heading commands for its locomotion policy. Long-distance tasks execute empty-hand cyclic locomotion followed by stopping and local alignment before entering the next interaction skill (see Sec.~\ref{sec:limitations} for analysis of loaded carrying).
\section{Experiments}
\label{sec:experiments}

We evaluate joint interaction tracking and executable skill composition in physical simulation on G1-Inspire and H2-Dex5, supplemented by qualitative real-world rollouts on G1. Every reported success requires a complete physical rollout and protocol-specific completion checks.

\subsection{Setup and Matched Tracking}
G1 controls 29 body and 12 active finger joints; H2 controls 29 body and 32 active finger joints with eight coupled finger joints. We evaluate under two initialization protocols: a \textit{fixed start} beginning at the approach prefix, and \textit{reference-state initialization (RSI)} starting at later interaction phases. Operational interaction verification requires completing the reference horizon while satisfying physical object-interaction criteria: lifting tasks require an object rise $>5$\,cm, mesh-bottom clearance $>2$\,cm, sustained labeled-hand contact $>1$\,N, and hand--object relative speed $<0.2$\,m/s (see supplement), while push/drag tasks require verified horizontal displacement and sustained contact. Fine-grained force-closure grasp certification is evaluated separately via a post-hoc 200\,Hz audit (Sec.~\ref{sec:limitations}).

\begin{table}[t]
\centering
\caption{\textbf{Matched G1 tracking comparison.} \ours vs.\ a PPO tracker with identical rewards, references, assets, and action definitions, both trained for $\sim$9\,h. Counts pool two policy seeds (20 training and 5 held-out clips) from the clip start (Fixed) and three later reference starts per clip (RSI). \textbf{Comp.}: operational interaction completion; \textbf{Surv.}: mean survived horizon fraction.}
\label{tab:tracking}
\small
\begin{tabular}{llcccc}
\toprule
\multirow{2}{*}{Split} & \multirow{2}{*}{Start} & \multicolumn{2}{c}{Comp. ($\uparrow$)} & \multicolumn{2}{c}{Surv. ($\uparrow$)} \\
\cmidrule(lr){3-4} \cmidrule(lr){5-6}
 & & PPO & \ours & PPO & \ours \\
\midrule
Train & Fixed & 0/40 & \textbf{34/40} & 0.284 & \textbf{0.893} \\
Train & RSI & 13/120 & \textbf{93/120} & 0.322 & \textbf{0.838} \\
\midrule
Held-out & Fixed & 0/10 & \textbf{6/10} & 0.198 & \textbf{0.753} \\
Held-out & RSI & 0/30 & \textbf{23/30} & 0.172 & \textbf{0.646} \\
\bottomrule
\end{tabular}
\end{table}

We compare \ours against model-free PPO~\cite{schulman2017proximalpolicyoptimizationalgorithms} on G1-Inspire using matched rewards, references, assets, action spaces, and a $\sim$9-hour training budget across two policy seeds (20 training and 5 held-out clips). As reported in Table~\ref{tab:tracking}, \ours achieves $34/40$ (85.0\%) fixed-start and $93/120$ (77.5\%) RSI training completions, compared to $0/40$ and $13/120$ for PPO. On held-out clips, \ours generalizes to $6/10$ (60.0\%) fixed-start and $23/30$ (76.7\%) RSI completions (versus $0/10$ and $0/30$ for PPO), while roughly doubling the mean survived horizon fraction.

This large performance gap highlights the sample-efficiency advantage of differentiating directly through a learned coupled dynamics model: whereas model-free PPO struggles with sparse contact rewards and high-dimensional whole-body--finger credit assignment under a 9-hour budget, \ours propagates exact kinematic and object-tracking gradients through short imagined rollouts, rapidly discovering balanced, contact-consistent trajectories that generalize even to unseen clips.

\subsection{Contact Objectives}
\begin{table}[t]
\centering
\caption{\textbf{H2 contact-objective ablation.} Clothes-stand task across eight training and two held-out clips (four starts per clip per seed), pooled across four paired policy seeds (41--44). \textbf{SCALE} adds proximity and thumb--finger opposition objectives to kinematic tracking.}
\label{tab:ablation}
\small
\begin{tabular}{llcc}
\toprule
Hours & Objective & Train Lift ($\uparrow$) & Held-out Lift ($\uparrow$) \\
\midrule
15 & SCALE & 88/128 & 21/32 \\
18 & Tracking only  & 39/128 & 7/32 \\
18 & \textbf{SCALE } & \textbf{102/128} & \textbf{28/32} \\
\bottomrule
\end{tabular}
\end{table}

We ablate the contribution of our contact-aware proximity and thumb--finger opposition objectives (\textbf{SCALE}) against pure kinematic tracking on H2-Dex5 clothes-stand interactions across four paired policy seeds (seeds 41--44; 8 training and 2 held-out clips, 4 starts per clip). As shown in Table~\ref{tab:ablation}, SCALE reaches $88/128$ training and $21/32$ held-out hand-associated lifts at 15 hours. At 18 hours, SCALE increases training lift completion from $39/128$ (30.5\%) to $102/128$ (79.7\%) and boosts held-out lift completion nearly fourfold from $7/32$ (21.9\%) to $28/32$ (87.5\%), confirming the effectiveness of differentiable contact objectives for articulated-hand manipulation.

Notably, while pure kinematic tracking often reaches the vicinity of the clothes stand without establishing load-bearing finger wrap, the proximity term guides the palm and phalanges onto the slender vertical pole, and the thumb--finger opposition objective enforces antipodal finger closure. This prevents premature slip during upward lifting, explaining the nearly fourfold improvement on unseen clothes-stand instances.

\subsection{Multi-Category Interaction Tracking}
\begin{table}[t]
\centering
\caption{\textbf{Multi-category interaction completion.} \textbf{Top:} H2-Dex5 completion under SCALE (40 starts per complete batch; 28 evaluated starts for Floor lamp seed 43). \textbf{Bottom:} G1-Inspire completion at matched 6-hour checkpoints (120 starts per category and policy seed).}
\label{tab:multicategory}
\small
\begin{tabular}{lccc}
\toprule
\multicolumn{4}{c}{\textbf{H2-Dex5}} \\
\midrule
Category & Hours & Seed & Success / attempts ($\uparrow$) \\
\midrule
Floor lamp & 15 & 41 & 35/40 \\
Floor lamp & 15 & 42 & 31/40 \\
Floor lamp & 15 & 43 & 23/28 \\
Wooden chair & 15 & 42 & 31/40 \\
Large table & 12 & 42 & 31/40 \\
White chair & 15 & 42 & 20/40 \\
Trash can & 15 & 42 & 25/40 \\
Small box & 15 & 42 & 21/40 \\
Small table & 15 & 42 & 23/40 \\
Plastic box & 15 & 42 & 32/40 \\
\midrule
\multicolumn{4}{c}{\textbf{G1-Inspire (6\,h Policy Seeds)}} \\
\midrule
Category & Seed 41 & Seed 42 & Seed 43 \\
\midrule
Small box & 105/120 & 103/120 & 102/120 \\
Large table & 118/120 & 114/120 & 117/120 \\
Small table & 115/120 & 112/120 & 116/120 \\
White chair & 77/120 & 83/120 & 92/120 \\
Wooden chair & 88/120 & 86/120 & 91/120 \\
\bottomrule
\end{tabular}
\end{table}

\begin{figure*}[t]
\centering
\includegraphics[width=\textwidth]{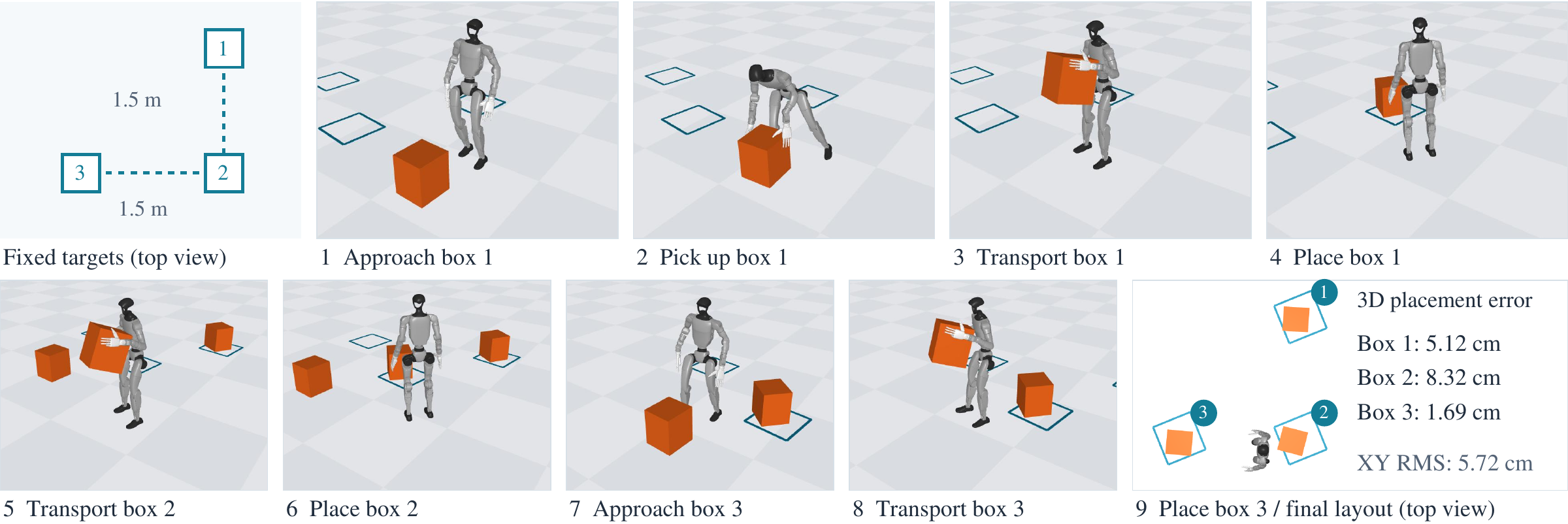}
\caption{\textbf{G1 three-box placement at fixed targets.} Cyan outlines mark fixed target poses (1.5\,m L-shaped layout). Frames reconstruct one continuous 86.66\,s episode without resets or pose overrides. Full-task completion requires three verified lifts, 3D position errors $\leq 15$\,cm, yaw/tilt $\leq 15^\circ$, settling speed $\leq 0.05$\,m/s, clear hands, prior-box disturbance $\leq 5$\,cm$/10^\circ$, and no unintended contacts. Repeated runs achieve $2/2$ completions with 3D errors of 5.12, 8.32, and 1.69\,cm (5.72\,cm XY RMS).}
\label{fig:g1_place_task}
\end{figure*}

To assess scaling across diverse object geometries, we train single-category policies from random initialization across eight categories on H2-Dex5 (40 starts per complete batch) and five categories on G1-Inspire (matched 6-hour checkpoints, 120 starts per policy seed across three seeds). Table~\ref{tab:multicategory} summarizes per-category operational completion. On H2-Dex5, \ours achieves 50.0\%--87.5\% completion across floor lamps, chairs, tables, trash cans, and boxes. On G1-Inspire, \ours achieves consistently strong completion across all five tested categories (64.2\%--98.3\%), demonstrating reliable whole-body and multi-finger tracking across varied object geometries. (See Supp.\ Fig.~\ref{fig:h2_floorlamp_suppl} for per-frame 200\,Hz bimanual grasp analysis on the floor-lamp task.)

Across categories, compact or broad-surface objects such as boxes and tables exhibit the highest completion rates ($85.0\%$--$98.3\%$ on G1-Inspire), as planar surfaces provide generous contact margins for bimanual palm and finger support. Conversely, articulated or high-center-of-mass geometries such as white chairs ($64.2\%$--$76.7\%$ on G1; $50.0\%$ on H2) and slender floor lamps ($57.5\%$--$87.5\%$ on H2) demand tighter wrist orientation alignment to prevent tipping during initial lift, yet \ours consistently achieves robust physical execution without category-specific reward retuning.

\subsection{Skill Composition and Trajectory Retrieval}
\begin{table}[t]
\centering
\caption{\textbf{GPT-authored code vs.\ fixed order.} Full-task completion (including placement, release, and departure checks) using identical registered controllers.}
\label{tab:agent_composition}
\small
\begin{tabular}{llcc}
\toprule
Robot & Layout & GPT ($\uparrow$) & Fixed ($\uparrow$) \\
\midrule
H2 & Fixed Layout A & 8/10 & 8/10 \\
H2 & Fixed Layout B & \textbf{9/10} & 8/10 \\
H2 & Random Layout & \textbf{8/10} & 2/10 \\
G1 & Fixed Layout C & \textbf{9/10} & 5/10 \\
\bottomrule
\end{tabular}
\end{table}

\paragraph{GPT-authored planning vs.\ fixed order}
Table~\ref{tab:agent_composition} evaluates full-task multi-stage composition—including approach, interaction, release, settling, and departure checks—comparing GPT-authored planning code against a fixed-order baseline sharing identical registered controllers and local geometric queries. Across fixed and randomized multi-object layouts, GPT-authored plans match or outperform fixed execution sequences (e.g., $8/10$ vs.\ $2/10$ on H2 Random Layout and $9/10$ vs.\ $5/10$ on G1 Fixed Layout C), confirming that LLM-generated programs can reliably orchestrate verified skills directly from task descriptions without hand-written skill orders.

\begin{table}[t]
\centering
\caption{\textbf{Frozen empty-hand cyclic locomotion.} Successful completions out of 5 starts without training or intermediate resets across requested reference periods $N$.}
\label{tab:cyclic_walk}
\scriptsize
\begin{tabular}{lcccccc}
\toprule
Robot & $N{=}5$ & $N{=}10$ & $N{=}20$ & $N{=}50$ & $N{=}100$ & $N{=}200$ \\
\midrule
G1 & 5/5 & 5/5 & 5/5 & 5/5 & 5/5 & 5/5 \\
H2 & 5/5 & 5/5 & 5/5 & 5/5 & 5/5 & 5/5 \\
\bottomrule
\end{tabular}
\end{table}

\paragraph{Frozen cyclic locomotion}
Table~\ref{tab:cyclic_walk} evaluates frozen walking controllers extended via automatic $\mathrm{SE}(2)$ cyclic retrieval without additional training or intermediate resets. Both G1 and H2 complete all five starts at every tested horizon from 5 up to 200 reference periods (achieving 16.35\,m root displacement at $N{=}20$ on G1). Specifically, G1 tracks the continued full-body reference directly, whereas H2 tracks derived root velocity and heading commands while maintaining its internal gait clock.

\begin{table}[t]
\centering
\caption{\textbf{Long-distance multi-object composition (3--10\,m spacing).} Full-task completion with frozen controllers comparing GPT and fixed-order planners with cyclic locomotion retrieval against finite-horizon short-walk controls.}
\label{tab:longrange}
\scriptsize
\begin{tabular}{llccc}
\toprule
Robot & Layout & GPT + loops & Fixed + loops & Short walks \\
\midrule
G1 & Far Layout A & \textbf{9/10} & \textbf{9/10} & 0/10 \\
G1 & Far Layout B & \textbf{9/10} & \textbf{9/10} & 0/10 \\
H2 & Far Layout A & \textbf{9/10} & 8/10 & 0/10 \\
H2 & Far Layout B & \textbf{10/10} & 7/10 & 0/10 \\
\bottomrule
\end{tabular}
\end{table}

\paragraph{Long-distance multi-object tasks}
When objects are spaced 3--10\,m apart, cyclic empty-hand locomotion bridges consecutive interaction skills (Table~\ref{tab:longrange}). Without cyclic retrieval, the original finite-horizon walking references fail on every attempt ($0/10$ across all four distant layouts on both G1 and H2). Incorporating cyclic retrieval enables both GPT-authored plans ($9/10$ to $10/10$) and fixed-order sequences ($7/10$ to $9/10$) to reliably complete long-horizon rearrangement tasks.

\begin{table}[t]
\centering
\caption{\textbf{Continuous multi-stage composition benchmarks.} Each row evaluates the full multi-stage chain in a single persistent physical scene without resets.}
\label{tab:composition}
\scriptsize
\setlength{\tabcolsep}{5pt}
\begin{tabular}{llc}
\toprule
Robot & Task & Success / attempts ($\uparrow$) \\
\midrule
G1 & Approach: floor lamp & 10/12 (83.3\%) \\
G1 & Approach: tripod & 12/12 (100.0\%) \\
G1 & Approach: chair & 11/12 (91.7\%) \\
G1 & Five-object chain & 5/10 (50.0\%) \\
G1 & Six-object chain & 6/10 (60.0\%) \\
\midrule
H2 & Two-object chain & 18/20 (90.0\%) \\
H2 & Five-object chain & 8/20 (40.0\%) \\
H2 & Six-object chain & 8/20 (40.0\%) \\
H2 & Placement and departure & 5/20 (25.0\%) \\
\bottomrule
\end{tabular}
\end{table}

\paragraph{Continuous multi-object chains}
Table~\ref{tab:composition} further evaluates continuous multi-stage execution chains in a single persistent physical scene without intermediate resets, scaling up to five- and six-object manipulation sequences on both G1 ($50.0\%$--$60.0\%$) and H2 ($40.0\%$). Figure~\ref{fig:g1_place_task} illustrates a continuous 86.66\,s G1 episode rearranging three boxes onto fixed L-shaped targets without resets or pose overrides ($2/2$ operational completions, 5.72\,cm XY RMS placement error, and zero unintended contact with previously placed boxes).

The advantage of LLM-generated programs is most pronounced on randomized layouts (e.g., $8/10$ vs.\ $2/10$ on H2 Random Layout), where static execution orders frequently encounter unreachable or blocked intermediate states. By inspecting the initial scene snapshot and leveraging stage-boundary validator feedback, GPT-authored scripts dynamically adapt traversal order and cycle counts without requiring hand-crafted state machines.

\subsection{Real-World Deployment on Unitree G1}
\label{sec:real_robot}
To validate physical sim-to-real transferability, we deploy our whole-body interaction controller zero-shot onto a physical Unitree G1 humanoid robot (standard non-dexterous-hand configuration, executing bimanual whole-body grasping and lifting) at 50\,Hz (Fig.~\ref{fig:overview}, bottom). Onboard IMU and joint encoders supply proprioceptive history, while an external tracking system provides the 6-DoF pose of a $1.3$\,kg box ($0.40 \times 0.30 \times 0.40$\,m). During simulation training, we apply domain randomization over link friction, object mass, PD actuator gains, and observation noise, alongside the action-rate penalty in Eq.~\eqref{eq:reward} to prevent high-frequency actuator chatter on hardware. Across 10 consecutive physical trials (including back-to-back approach--grasp--lift--place cycles spanning 21.3\,s in Fig.~\ref{fig:overview}), the policy achieves a $10/10$ success rate, smoothly coordinating whole-body posture and bimanual arm closure to lift and place the box without losing balance or requiring human intervention.

\subsection{World-Model Horizon and Failure Analysis}
\label{sec:analysis}
\paragraph{Short-horizon imagination trade-off}
A critical design choice in differentiable world-model control is the imagined rollout length $L$. Longer horizons propagate contact gradients further back into the approach phase, but multi-step prediction errors in discontinuous rigid-body contact accumulate over time. Using groupwise normalized losses $\mathcal{L}_{\mathrm{wm}}$ (Eq.~\eqref{eq:model}) balances gradient magnitudes across root, body, finger, and object channels, allowing short horizons ($L \le 16$ steps, or $0.32$\,s at 50\,Hz) paired with the terminal value critic $V_\psi$ to provide low-variance policy updates without model exploitation.

\paragraph{Long-horizon failure breakdown}
Analyzing unsuccessful episodes in multi-object composition (Tables~\ref{tab:agent_composition} and~\ref{tab:longrange}) reveals three primary failure modes: (1) \emph{interaction slip on slender geometries}, where high-center-of-mass objects (e.g., floor lamps and clothes stands) tip during initial contact; (2) \emph{entry-alignment timeouts}, where accumulated odometry drift during multi-cycle traversal leaves the robot outside the interaction skill's entry precondition; and (3) \emph{release clearance violations}, where residual finger contact perturbs the object during departure. These observations directly motivate integrating closed-loop visual correction and explicit penetration/force-closure penalties in future iterations.
\section{Conclusion and Limitations}
\label{sec:conclusion}
\label{sec:limitations}

We presented \ours, a unified framework combining differentiable robot--finger--object world models with statically verified LLM skill composition for agile humanoid object interaction. By coupling learned dynamics with exact forward kinematics and contact-aware proximity and thumb--finger opposition objectives, \ours substantially outperforms model-free PPO in matched tracking ($34/40$ vs.\ $0/40$ fixed-start completions on G1) and boosts held-out multi-finger lift completion from $7/32$ to $28/32$ on H2 clothes-stand tasks. Furthermore, our verified skill registry, 50\,Hz state-preserving executor, and automatic $\mathrm{SE}(2)$ cyclic locomotion retrieval enable GPT-authored plans to execute reset-free multi-object rearrangement across 3--10\,m layouts where finite-horizon controllers fail ($0/10$), validated alongside $10/10$ zero-shot physical deployment trials on G1.

In future work, we plan to incorporate explicit interpenetration penalties and tactile force-closure constraints into world-model rollouts to further improve whole-episode grasp certification (Supp.\ Sec.~\ref{supp:audit}) and mitigate cumulative hand--object slip during extended loaded carrying. Scaling multi-category training with closed-loop visual perception will also enable zero-shot generalization to unseen object geometries and arbitrary 6-DoF transport goals.

\section*{LLM Usage Statement}
Large language models were used in two capacities in this work: \emph{(1) As a core method component:} the high-level skill-composition planner queries a GPT model via the OpenAI Responses API to synthesize bounded Python task scripts against a statically verified skill registry (Sec.~\ref{sec:skills}); all generated programs, static-check rejections, and execution outcomes are logged and included in the reported evaluation denominators. \emph{(2) For manuscript polishing:} LLM writing assistants were used solely for grammar checking and language refinement during manuscript preparation. All experimental designs, simulator rollouts, evaluation metrics, figures, and claims were verified directly by the authors.

{
    \small
    \bibliographystyle{ieeenat_fullname}
    \bibliography{main}
}

\clearpage
\setcounter{page}{1}
\maketitlesupplementary
\appendix

\section{Implementation and Evaluation Details}
\label{sec:supp-implementation}
Sections~\ref{sec:supp-implementation}--\ref{sec:supp-grasp} document the protocols and evidence used in the main paper. Section~\ref{sec:supp-followup} records supplementary video evaluations with their own checkpoints, initializations, and denominators.

\subsection{State, Actions, and Kinematic Consistency}
The floating base state contains 3D position, orientation, and linear and angular velocities. The world model also predicts body joints, active and coupled finger joints, their velocities, and the independent object's 6-DoF pose and velocities. Auxiliary interaction channels are distinguished from physical pose metrics. Object quaternions are renormalized after each predicted update. G1-Inspire has 41 independent actions and H2-Dex5 has 61; passive finger joints follow their coupled mechanical linkages during action decoding. Action decoding, observation construction, and differentiable kinematics share the simulator's exact named joint ordering and coupling map.

A comparison is matched only when robot/object assets, reference identity and timing, action mapping, rewards, and early-termination thresholds agree. Object-category context identifies the known semantic object category via a one-hot code $c_o$ appended after continuous-feature normalization, reserving identical input dimensions across single-category and multi-category configurations.

\subsection{Reference Preparation and Dataset Audit}
\label{supp:data}
Initial object height is computed from the minimum transformed visual-mesh vertex rather than the object root coordinate. Cooperative multi-person references and sequences starting above the 0.20\,m ground-start filter are excluded. Across the full curation pipeline (Main Paper Table~\ref{tab:data_funnel}), 4,881 clips pass all physical scene checks (4,764 floor-only scenes and 117 scenes with support structures). During scene construction, 1,189 clips are filtered out due to invalid object collision geometry (862 clips), unstable object settling on the support surface (375 clips), or initial robot--support interpenetration (234 clips). Among usable sequences, OMOMO accounts for 82\% of the clips, whereas ParaHome contributes 109 usable clips out of 956 raw sequences. Additionally, 431 clips lack hand-contact annotations in the upstream dataset and are trained using whole-body and object tracking rewards without contact gating.

\paragraph{Approach and support height}
The interaction sequence remains the anchor for preparation. We adapt a walking prefix to its initial horizontal position and heading, with a stationary first frame and zero initial velocity. Prefix and interaction heights are treated independently so that adapting the approach does not elevate the original interaction above the support plane. Constant vertical offsets for the robot trajectory and object trajectory are computed as:
\begin{align}
 \Delta z_r &= \max\!\left(0, -\min_{t,k\in\mathcal F} z^r_{t,k}\right), \\
 \Delta z_o &= \max\!\left(0, -\min_{t,j\in\mathcal V_o} z^o_{t,j}\right),
\end{align}
where $\mathcal F$ samples the feet and $\mathcal V_o$ denotes the object visual-mesh vertices. Each correction translates only its corresponding trajectory. The prefix is adapted to the corrected interaction, with interpolation of root position, root orientation, and full-body joint coordinates across the transition, while object motion is held at its initial pose during the approach.

\paragraph{Arm and finger refinement}
We refine the interaction at the native 30\,Hz sampling rate. The first stage brings the arms and palm toward the intended contact region, and the second refines the five fingers for surface proximity under joint limits and passive couplings~\cite{zhang2026intermimicgen}. Palm proximity and fingertip fit are supervised separately during annotated contact intervals. Optimization displacements for shoulder, elbow, and wrist joints are smoothed using a 31-frame Savitzky--Golay filter:
\begin{equation}
 q^{\mathrm{sm}} = q^{\mathrm{src}} + \operatorname{SG}_{31}(q^{\mathrm{opt}} - q^{\mathrm{src}}).
\end{equation}
Finger angles are low-pass filtered directly, clipped to joint limits, and mapped through passive joint couplings before resampling to 50\,Hz with recomputed velocities.

\subsection{Operational Interaction Verification}
\paragraph{Contact and object motion}
Strict completion combines native tracking and execution checks with physical interaction checks for the reference type. Let $z^o_t$ denote the minimum object visual-mesh height and $h_t$ the vertical rise relative to initialization. The lift monitor requires both actual and reference maximum rise above 0.05\,m. Frames with $z^o_t > 0.02$\,m are counted as raised frames; a labeled hand must maintain $>1$\,N normal contact force in at least 10 raised frames and $\ge 20\%$ of raised frames. Hand--object relative velocity at contact link $w$ is
\begin{equation}
 v^{\mathrm{rel}}_w = v_w - v_o - \omega_o \times (p_w - p_o).
\end{equation}
At least 20\% of relevant labeled wrist samples must have $\|v^{\mathrm{rel}}_w\|_2 < 0.2$\,m/s. H2 floor-start checks also require initial mesh clearance $\le 0.02$\,m. For ground-sliding interactions, the scorer evaluates projected object displacement along the reference's horizontal motion (requiring at least half of the reference displacement), tracking error, and sustained labeled contact.

\paragraph{Embodiment-specific evaluators}
The H2 evaluator checks root height $\ge 0.45$\,m and root vertical-axis alignment $\ge 0.7$ at every control boundary, object position error $\le 0.25$\,m throughout, and final orientation error $\le 0.5$\,rad, measuring lift rise at the visual-mesh bottom. The G1 evaluator checks root height $\ge 0.40$\,m and vertical-axis alignment $\ge 0.5$ at every physics substep alongside native root tracking limits and object position error $\le 0.25$\,m, measuring lift rise at the object origin with visual-mesh clearance checks. Both evaluators verify finite states, four 5\,ms physics substeps per 20\,ms control step, zero solver overflow, and state continuity within $10^{-5}$.

\paragraph{Starts and denominators}
In Table~\ref{tab:multicategory}, H2 category batches contain eight training and two held-out clips with one head start and three fixed starts at quarter-clip intervals (40 starts per complete batch; 28 evaluated starts in the partial Floor-lamp seed-43 snapshot). G1 batches contain the same clip counts and combine head starts with three random reference-state initializations across three evaluation seeds, yielding 120 attempts per checkpoint. Execution errors are retained in attempted denominators, while unlaunched runs are excluded.

\subsection{Contact Objectives and Paired Seeds}
For hand $h$ and surface sample $j$, let $d_{hj}$ denote the nearest-surface distance in the object frame. Proximity averages $\exp(-d_{hj}/0.015)$ over palm and phalanx samples and then over contact-gated hands. Letting $u_{h1}$ point from the nearest object surface point toward the thumb tip and $u_{hj}$ toward fingertip $j$, thumb--finger opposition averages $(1 - u_{h1}^{\mathsf T} u_{hj})/2$. The SCALE objective adds $4.34(r_d + r_{\mathrm{opp}})$ to kinematic tracking alongside shared body--object distance terms.

\begin{table}[t]
\centering
\caption{\textbf{Strict lift verification across H2 policy seeds.} Clothes-stand task across eight training and two held-out clips (four starts per clip per seed), pooled across four paired policy seeds (41--44).}
\label{tab:contact_seeds}
\scriptsize
\setlength{\tabcolsep}{5pt}
\begin{tabular}{llcc}
\toprule
Hours & Objective & Train Lift ($\uparrow$) & Held-out Lift ($\uparrow$) \\
\midrule
18 & Tracking only (seeds 41--44) & 39/128 & 7/32 \\
18 & \textbf{+ SCALE (seeds 41--44)} & \textbf{102/128} & \textbf{28/32} \\
\bottomrule
\end{tabular}
\end{table}
Table~\ref{tab:contact_seeds} reports the four-seed clothes-stand comparison across policy seeds 41--44 under the strict lift verification protocol (eight training and two held-out clips, four starts per clip).

\section{Composition and Cyclic Retrieval Protocols}
\subsection{Registry, Program Validation, and Feedback}
The skill registry stores supported controller identities, object bindings, reference entries and endpoints, entry/completion predicates, and failure monitors. Prior to execution, GPT receives the measured initial scene snapshot and generates a bounded Python generator invoking only registered APIs. Static validation rejects unsupported syntax, arbitrary imports, reflection, external network/file access, unbounded loops, invalid category bindings, and unregistered targets. Simulation pauses during planning, and before/after state snapshots verify physical invariance.

At stage boundaries, local validators return completion and failure diagnostics to the generator. For long-distance H2 navigation, local deterministic geometry queries compute remaining cycle counts and headings from the current root pose and next entry region—shared identically with the fixed-order baseline without online LLM queries. During handoffs, the numerical executor preserves continuous physical state without resets and installs the incoming controller's observation history and action decoder. Full-task scoring includes all required stages alongside placement, handback, departure, and retained-object checks. Every launched attempt—including static-check rejections, timeouts, or unreached stages—is counted in the reported denominators.

\subsection{Cyclic Walking and Long-Distance Controls}
\label{sec:supp-cyclic}
Cyclic retrieval matches contact-phase windows, joint configurations and velocities, root height and tilt, heading-aligned velocities, and foot clearance, requiring both left and right touchdown events within the candidate cycle. A single $\mathrm{SE}(2)$ transform $D = G_e G_s^{-1}$ is accumulated across repetitions and applied identically to robot and paired object references, while a cubic Hermite offset smoothly blends seam transitions over a fixed window with derivatives recomputed on $\mathrm{SO}(3)$.

In frozen empty-hand horizon tests (Table~\ref{tab:cyclic_walk}), no weights are updated and no intermediate resets occur; G1 tracks the continued full-body reference directly, whereas H2 tracks derived root velocity and heading commands while maintaining its internal gait clock. In long-distance rearrangement benchmarks (Table~\ref{tab:longrange}), short-walk controls omit cyclic retrieval and retain the original finite walking reference from the same far-start initial states, yielding $0/10$ completion across all four layouts.

In loaded carrying audits, repeating object-carrying cycles on H2 passes Grade B checks at $N{=}10$ ($6/15$ and $3/15$ runs across two checkpoints) and achieves $0/5$ at $N{=}20$ and $N{=}50$, with passing episodes exhibiting 5.9--18.1\,mm peak hand--object penetration. Under an extended-carry criterion (requiring $\ge 10$\,s continuous lift $>2$\,cm, root height $>0.5$\,m, sustained hand contact, and $\ge 3$\,m box displacement), an H2 large-box policy enters on $7/20$ starts and satisfies the carry criterion on $5/20$ (reaching up to 9.14\,m displacement over 13.76\,s) before terminating on root-height limits prior to placement ($0/20$ full pick--carry--place completions), motivating empty-hand cyclic traversal between registered interaction endpoints.

\subsection{Continuous Multi-Stage Composition Context}
\label{sec:supp-historical-composition}
Main Paper Table~\ref{tab:composition} summarizes continuous multi-stage composition benchmarks executed in a single persistent physical scene without resets, including single-object approach-to-interaction transitions, multi-object chains up to six objects, and sequential placement and departure tasks. For the three-box rearrangement task (Main Paper Fig.~\ref{fig:g1_place_task}), repeated evaluations across two grid configurations pass $2/2$ trials (all six operational lifts verified). The placement criteria verify settling speed over the final ten release steps and positive reconstructed visual-mesh hand clearance, achieving raw/fitted XY layout RMS errors of 0.057/0.036\,m and 0.034/0.022\,m, respectively, with zero unintended contact or disturbance to previously placed boxes during subsequent transport stages.

\begin{figure*}[p]
\centering
\includegraphics[width=\textwidth]{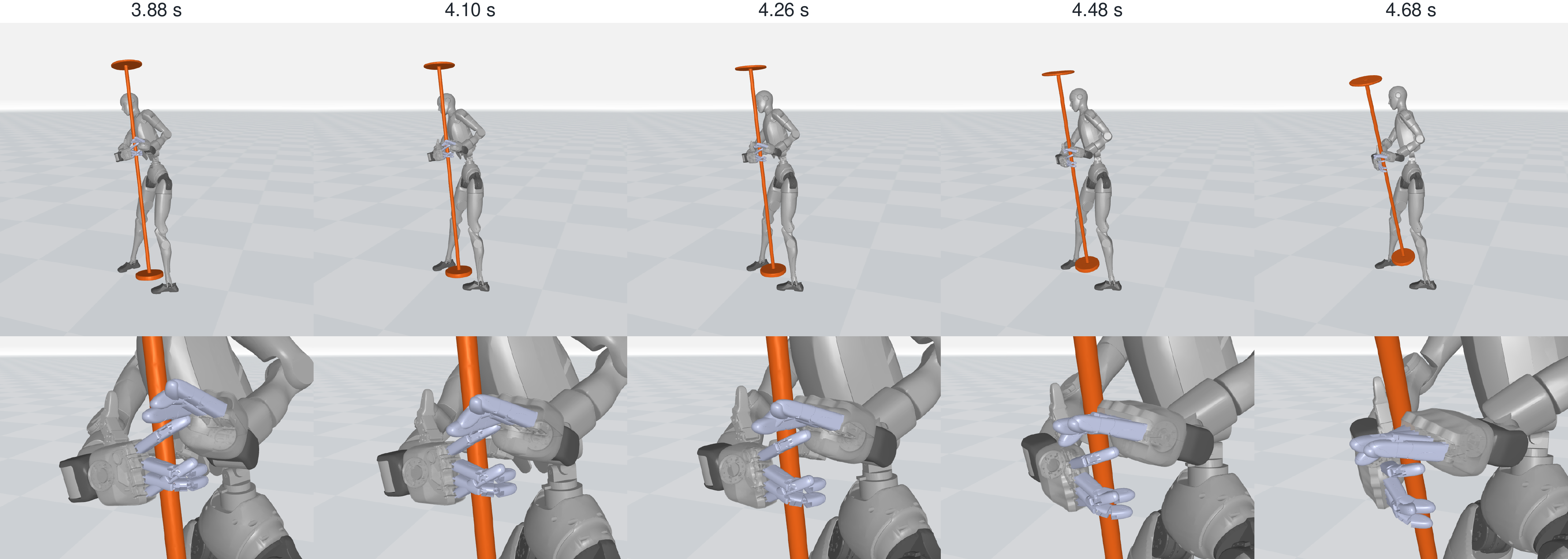}
\caption{\textbf{H2-Dex5 bimanual grasp of a floor lamp.} \textbf{Top:} full-body views; \textbf{bottom:} hand close-ups at five instants (3.88, 4.10, 4.26, 4.48, and 4.68\,s), reconstructed from recorded simulator states. All five selected instants pass per-frame checks from 200\,Hz contact records: opposing bimanual contacts $>1$\,N each (normals $>120^\circ$ apart), fingers and palms supplying $\ge 80\%$ of positive upward contact load and object weight, hand--object penetration $<5$\,mm ($0.89$--$1.40$\,mm), mesh-bottom clearance $>2$\,cm, and zero load-bearing body contact. Across the full episode (1,062 lifted substeps), peak penetration reaches 18.941\,mm, classifying the complete rollout as Grade B.}
\label{fig:h2_floorlamp_suppl}
\end{figure*}

\section{Grasp Audit and Existing Illustrations}
\label{sec:supp-grasp}
\label{supp:audit}

\subsection{Whole-Episode Grading}
The physical grasp audit combines recorded 200\,Hz contact forces with mesh-geometry checks. A lifted sample has visual-mesh clearance above 2\,cm. Whole-episode Grade A certification requires at least 10 raised control frames, effective opposed contact ($>1$\,N per pair, with thumb--finger normals $>90^\circ$ apart or bimanual normals $>120^\circ$ apart) in at least 80\% of lifted samples, fingers and palms supplying at least 80\% of summed positive upward contact load (and non-hand body links at most 10\%), and peak hand--object penetration below 5\,mm throughout.

Episodes with effective hand contact in fewer than 20\% of lifted samples, non-hand support carrying at least half of the positive upward load, or penetration $>20$\,mm in at least 10\% of lifted samples are assigned Grade C; remaining valid lifts with effective contact that fall short of Grade A receive Grade B. Note that the standard H2 and G1 simulation assets filter robot--robot self-collision pairs while keeping hand--object and ground collisions active (audited Grade A rollouts exhibit 21.11--22.16\,mm intra-hand and 19.17--32.22\,mm inter-hand hull overlaps).

\subsection{Audited Cohorts and Selected Frames}
Across an initial independent audit of 701 operational videos, 684 episodes satisfy Grade B, eight are Grade C, and nine remain ungraded. A subsequent audit of H2 clothes-stand rollouts records one whole-episode Grade A certification among five audited episodes, and $21/120$ whole-episode Grade A certifications across an expanded multi-checkpoint evaluation pool.

\begin{figure*}[p]
\centering
\includegraphics[width=0.9\textwidth]{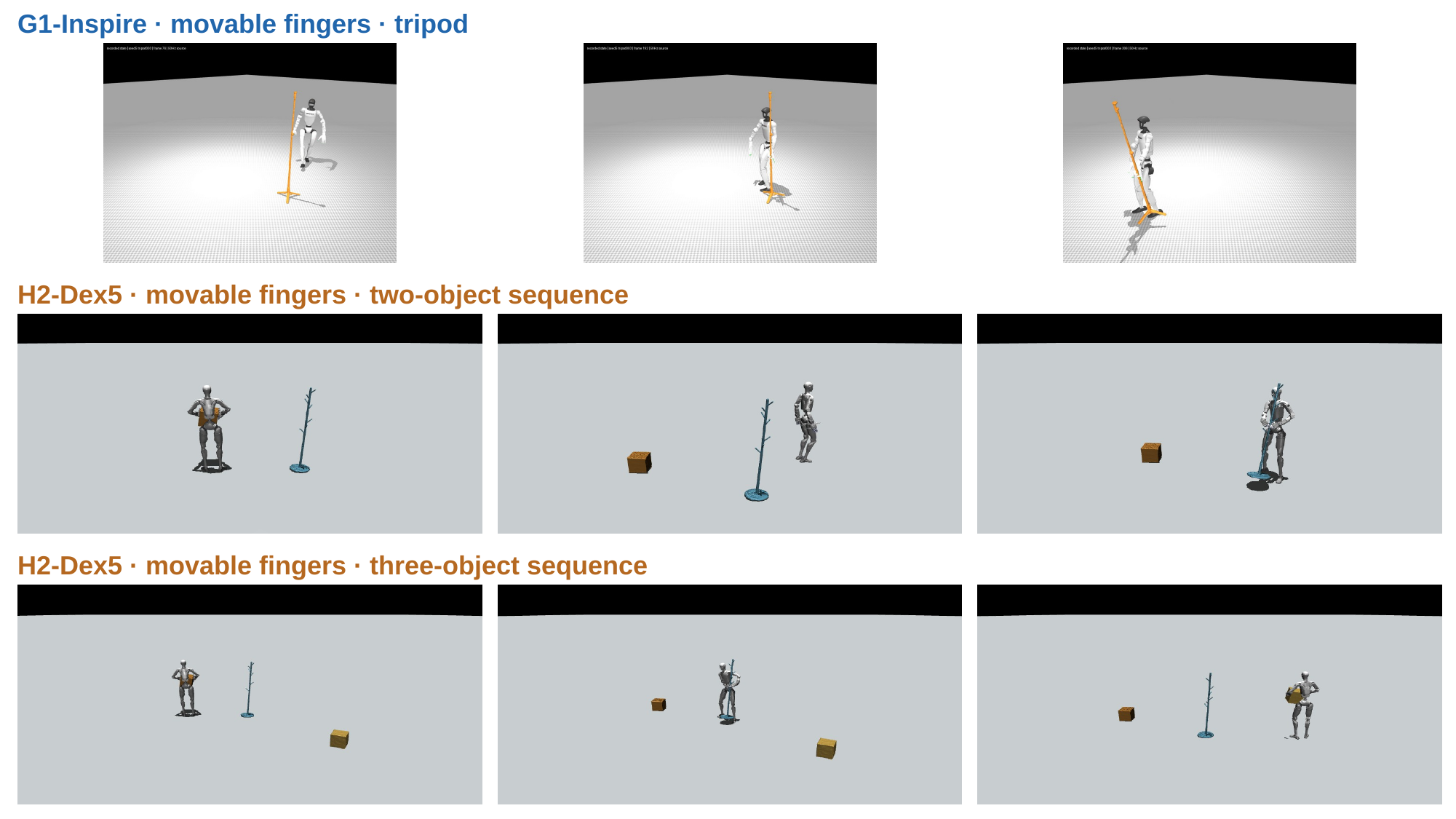}
\caption{\textbf{Existing recorded interaction rollouts.} Temporal samples from a G1-Inspire tripod skill and H2-Dex5 continuous multi-object executions. Objects persist across locomotion and interaction stages under operational completion metrics.}
\label{fig:qualitative}
\end{figure*}

Figure~\ref{fig:h2_floorlamp_suppl} illustrates a fine-grained 200\,Hz bimanual grasp analysis on the H2-Dex5 floor-lamp task across five sampled instants (3.88, 4.10, 4.26, 4.48, and 4.68\,s). Original 200\,Hz contact records show opposing bimanual contact angles of $167.17^\circ$--$179.84^\circ$ with $>1$\,N force, 100\% upward load borne by fingers and palms ($0.92$--$1.92\times$ object weight), $0.885$--$1.399$\,mm hand--object penetration, $10.44$--$19.84$\,cm ground clearance, and zero body--object normal force, while the full episode (1,062 lifted substeps out of 1,364 recorded substeps; 94.73\% opposed contact; 95.76\% hand upward load) is classified as Grade B due to a peak penetration of 18.941\,mm. Figure~\ref{fig:qualitative} provides additional qualitative rollouts of G1 tripod interaction and H2 continuous multi-object execution under operational completion metrics.

\section{Follow-Up Video Evaluations}
\label{sec:supp-followup}
\begin{figure*}[p]
\centering
\includegraphics[width=\textwidth]{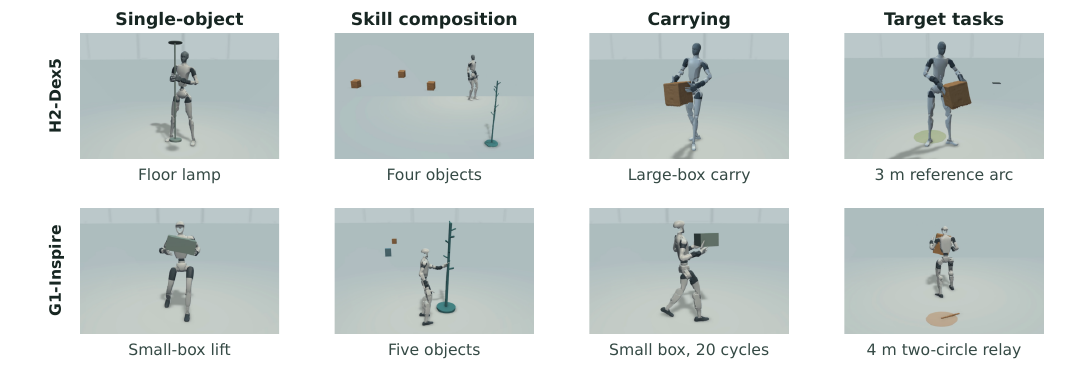}
\caption{\textbf{Measured H2-Dex5 and G1-Inspire rollouts from the video appendix.} \textbf{Top:} H2 floor-lamp interaction, four-object fixed composition, large-box carry, and $3$\,m reference-arc target. \textbf{Bottom:} G1 small-box lift, five-object GPT composition, $20$-cycle small-box carry, and $4$\,m two-circle box relay.}
\label{fig:supp-followup-simulation}
\end{figure*}

The supplementary videos present measured simulation rollouts and real-robot excerpts. Figure~\ref{fig:supp-followup-simulation} previews representative H2 and G1 tasks, with each reported fraction evaluated under its corresponding protocol denominator.

\subsection{Single-Object Interaction}
\label{sec:supp-single-object-videos}

\paragraph{H2-Dex5}
In extended single-object evaluations, a large-box controller combining a walking approach, a 315-step interaction reference, and a 100-step standing takeover completes the lift audit on $8/24$ trials (with a 13.42\,s continuous rollout shown in the video gallery). Additional ground-interaction evaluations cover white-chair and large-table sliding tasks (Table~\ref{tab:supp-followup-interaction}). Furthermore, six teacher-assisted H2 rollouts (covering large-box lift/shifts, large-table lift, wooden-chair lift, and trash-can lift) pass both strict task gates and whole-episode Grade A certification; distilling these demonstrations via behavior cloning produces a clothes-stand student policy achieving Grade A on $5/7$ evaluation trials without live teacher guidance, alongside specialized left-arm tripod and phase-feedback large-box controllers. Enabling all 845 robot self-collision pairs yields $32/40$ strict floor-lamp completions ($2/40$ for a 12-hour single-seed checkpoint, both Grade B).

\paragraph{G1-Inspire}
An extended single-seed tracking evaluation achieves $34/240$ training-clip head-start lift completions and $348/3,232$ scored completions across mixed object categories and start offsets, including small-box lifts, large-table slides, and mid-motion tripod recoveries from frame 259 (Table~\ref{tab:supp-followup-interaction}).

\begin{table}[!ht]
\centering
\scriptsize
\setlength{\tabcolsep}{5pt}
\caption{\textbf{Strict completions for selected single-object evaluations.} Each row uses its own frozen evaluation cohort and protocol gates.}
\label{tab:supp-followup-interaction}
\begin{tabular}{@{}llr@{}}
\toprule
Robot & Evaluation & Passes / attempts \\
\midrule
H2 & White chair, ground slide & 7/12 \\
H2 & Large table, ground slide & 31/40 \\
H2 & Floor lamp, archived policy & 153/200 \\
H2 & Clothes stand, cloned student & 7/7 \\
H2 & Tripod, fitted left arm & 13/24 \\
H2 & Large box, phase feedback & 16/24 \\
H2 & Floor lamp, legacy collision on & 32/40 \\
G1 & Small box, category continuation & 87/120 \\
G1 & Large table, ground slide & 81/120 \\
\bottomrule
\end{tabular}
\end{table}

\subsection{Skill Composition and Target Transport}
\label{sec:supp-target-transport}
Table~\ref{tab:supp-followup-transport} summarizes follow-up multi-object composition and goal-directed box transport benchmarks. In randomized multi-box gathering, GPT-authored plans achieve $513/600$ completions versus $410/600$ for fixed-order execution. For specified planar target positions (evaluated across five distances from 2 to 10\,m, four bearings, and 20 trials per cell), a geometric two-circle carry-and-place relay planner updates remaining hops from measured box poses after each release, achieving $295/400$ strict placements (3D error $\le 0.25$\,m, yaw error $\le 15^\circ$) on G1 and $231/400$ on H2, outperforming matched single-hop ($188/400$) and handoff-weighted graph-search ($146/400$) baselines.

\begin{table}[!ht]
\centering
\scriptsize
\setlength{\tabcolsep}{5pt}
\caption{\textbf{Strict task completions for follow-up skill composition and target transport}, grouped by their original evaluation cohorts.}
\label{tab:supp-followup-transport}
\begin{tabular}{@{}llr@{}}
\toprule
Robot & Evaluation & Passes / attempts \\
\midrule
H2 & Four objects, fixed order & 10/20 \\
G1 & Five objects, GPT & 11/20 \\
G1 & Fixed L-shaped box placement & 2/2 \\
G1 & Randomized gathering, GPT & 513/600 \\
G1 & Randomized gathering, fixed & 410/600 \\
G1 & Two-circle box relay & 295/400 \\
G1 & Matched single hop & 188/400 \\
G1 & Handoff-weighted graph search & 146/400 \\
H2 & Two-circle box relay & 231/400 \\
\bottomrule
\end{tabular}
\end{table}

\subsection{Cyclic Carrying and Reference-Arc Targets}
\label{sec:supp-followup-carry}
Table~\ref{tab:supp-cycle-followup} reports follow-up cyclic-carrying evaluations where the robot transitions directly from pickup into repeated held-walking cycles with a dynamic object. G1 sustains small-box carrying for $10/10$ trials at 10 cycles and $10/20$ at 100 cycles, and small-table carrying for $19/20$ trials at 100 cycles, while H2 large-box carrying passes $1/5$ at 10 cycles. In native reference-arc target tests (requiring the carrying root to enter a 0.33\,m target disk and complete two follow-through cycles), G1 small-box carrying passes $8/10$, $9/10$, and $7/10$ at 3, 5, and 8\,m arc distances, while H2 large-box carrying passes $7/10$ at 3\,m.

\begin{table}[!ht]
\centering
\scriptsize
\setlength{\tabcolsep}{6pt}
\caption{\textbf{Follow-up cyclic-carry completion} under each original evaluation protocol.}
\label{tab:supp-cycle-followup}
\begin{tabular}{llrr}
\toprule
Robot & Object & Cycles & Strict passes \\
\midrule
H2 & Large box & 10 & 1/5 \\
G1 & Small box & 10 & 10/10 \\
G1 & Small box & 20 & 6/10 \\
G1 & Small box & 50 & 3/10 \\
G1 & Small box & 100 & 10/20 \\
G1 & Small table & 50 & 4/10 \\
G1 & Small table & 100 & 19/20 \\
\bottomrule
\end{tabular}
\end{table}

% \subsection{Real-Robot Footage}
% \label{sec:supp-real-videos}
% Consistent with Main Paper Sec.~\ref{sec:real_robot}, the physical Unitree G1 (standard non-dexterous-hand configuration) achieves $10/10$ successful multi-stage lift-and-place trials on the $1.3$\,kg cardboard box. The supplementary video gallery presents continuous real-time excerpts from seven trials (trials 1, 2, 3, 5, 6, 9, and 10) cropped to exclude human safety operators; trials 4, 7, and 8 are omitted from the visual gallery solely due to visual occlusion by the safety operator during the motion. Figure~\ref{fig:supp-g1-hardware-box} illustrates reaching, grasping, and lifting (trial 3) alongside carrying, lowering, and releasing (trial 2).

% \begin{figure*}[p]
% \centering
% \includegraphics[width=\textwidth]{figures/supp_g1_hardware_box.pdf}
% \caption{\textbf{Physical Unitree G1 box handling on hardware.} \textbf{Left:} reaching, grasping, and lifting in trial 3. \textbf{Right:} carrying, lowering, and releasing in trial 2. Frames proceed in chronological order from person-free crops of the laboratory recording.}
% \label{fig:supp-g1-hardware-box}
% \end{figure*}

\section{Additional Ablations and Analyses}
\label{sec:supp-additions}

This section presents controlled ablations and robustness analyses on the H2-Dex5 and G1 platforms using the same references, rewards, observations, and action spaces as the main paper unless explicitly noted. All evaluation denominators are reported independently and are not pooled with any table in the main paper or Sections~\ref{sec:supp-implementation}--\ref{sec:supp-followup}.

\subsection{Paired World-Model Ablation}
\label{sec:supp-add-wm-ablation}

To isolate the contribution of coupled robot--finger--object dynamics and policy gradients through predicted object motion, we compare the full \ours world model against two matched ablations trained from identical random initializations, references, rewards, observations, action spaces, and wall-clock budgets: (i) \emph{no action$\to$object gradient}, which retains object state prediction, object observations, and task rewards but stops policy gradients from flowing through predicted object dynamics; and (ii) \emph{no object prediction}, in which the world model omits object state transitions entirely. Each variant is trained across four policy seeds and evaluated on fixed starts of training clips (eight per seed) and held-out clips (two per seed) following the Main Paper Table~3 protocol.

\begin{figure*}[t]
  \centering
  \includegraphics[width=0.9\textwidth]{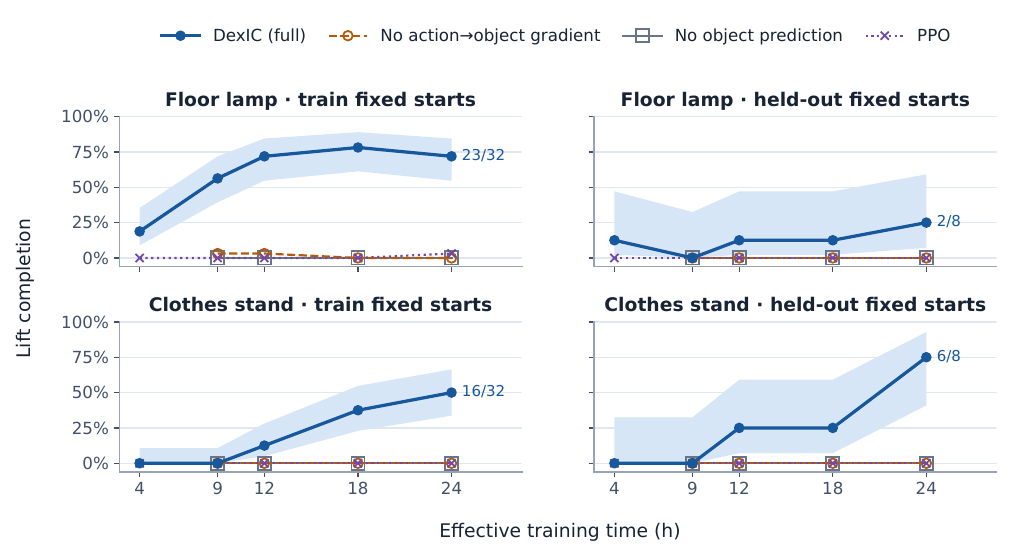}
  \caption{\textbf{Lift completion versus effective training hours for the paired world-model ablation.} Four seeds per arm; the shaded band denotes the Wilson 95\% confidence interval of the full \ours model.}
  \label{fig:supp-add-wm-ablation}
\end{figure*}

Table~\ref{tab:supp-add-wm-ablation} and Fig.~\ref{fig:supp-add-wm-ablation} demonstrate that from 12--18 training hours onward, the full coupled model achieves substantially higher lift completion than either ablation across both categories. At 24\,h, \ours reaches $23/32$ training and $2/8$ held-out lifts on the floor lamp (vs.\ $0/32$ and $0/8$ for both ablations), as well as $16/32$ training and $6/8$ held-out lifts on the clothes stand (vs.\ $0/32$ and $0/8$ for both ablations). Notably, on clothes-stand training clips at 24\,h, cutting the action$\to$object gradient still retains substantial nominal tracking completion ($17/32$ vs.\ $21/32$ for \ours), yet physical lift completion collapses completely ($0/32$ vs.\ $16/32$). This directly confirms that backpropagating gradients through coupled object dynamics is essential for load-bearing interaction rather than merely improving kinematic tracking. A positive control scoring the main-paper checkpoint under this evaluator reproduces its held-out lift count ($20/32$); because training fixed-start thresholds exhibit a systematic offset relative to the main-paper runner, rows in Table~\ref{tab:supp-add-wm-ablation} represent paired comparisons within a single consistent evaluator. No arm achieved whole-episode Grade A certification under this 24\,h protocol.

\begin{table*}[t]
\centering
\scriptsize
\setlength{\tabcolsep}{4pt}
\caption{\textbf{Paired world-model ablation on H2} (4 training seeds, fixed starts). Entries denote successes / trials. $\Delta$ reports \ours (Full) minus each ablation in percentage points (pp).}
\label{tab:supp-add-wm-ablation}
\resizebox{\textwidth}{!}{\begin{tabular}{llr ccc ccc cc}
\toprule
Object & Split & Hours & \multicolumn{3}{c}{Lift completion ($\uparrow$)} & \multicolumn{3}{c}{Task completion ($\uparrow$)} & \multicolumn{2}{c}{$\Delta$ lift (pp)} \\
\cmidrule(lr){4-6} \cmidrule(lr){7-9} \cmidrule(lr){10-11}
 & & & Full & No grad & No pred & Full & No grad & No pred & vs.\ No grad & vs.\ No pred \\
\midrule
Floor lamp & Train & 9 & \textbf{18/32} & 1/32 & 0/32 & \textbf{12/32} & 0/32 & 0/32 & $+53.1$ & $+56.3$ \\
Floor lamp & Train & 12 & \textbf{23/32} & 1/32 & 0/32 & \textbf{12/32} & 0/32 & 0/32 & $+68.8$ & $+71.9$ \\
Floor lamp & Train & 18 & \textbf{25/32} & 0/32 & 0/32 & \textbf{19/32} & 0/32 & 0/32 & $+78.1$ & $+78.1$ \\
Floor lamp & Train & 24 & \textbf{23/32} & 0/32 & 0/32 & \textbf{23/32} & 0/32 & 0/32 & $+71.9$ & $+71.9$ \\
\midrule
Floor lamp & Held-out & 9 & 0/8 & 0/8 & 0/8 & 0/8 & 0/8 & 0/8 & $0.0$ & $0.0$ \\
Floor lamp & Held-out & 12 & \textbf{1/8} & 0/8 & 0/8 & 0/8 & 0/8 & 0/8 & $+12.5$ & $+12.5$ \\
Floor lamp & Held-out & 18 & \textbf{1/8} & 0/8 & 0/8 & 0/8 & 0/8 & 0/8 & $+12.5$ & $+12.5$ \\
Floor lamp & Held-out & 24 & \textbf{2/8} & 0/8 & 0/8 & 0/8 & 0/8 & 0/8 & $+25.0$ & $+25.0$ \\
\midrule
Clothes stand & Train & 9 & 0/32 & 0/32 & 0/32 & 0/32 & 14/32 & 0/32 & $0.0$ & $0.0$ \\
Clothes stand & Train & 12 & \textbf{4/32} & 0/32 & 0/32 & 3/32 & 21/32 & 1/32 & $+12.5$ & $+12.5$ \\
Clothes stand & Train & 18 & \textbf{12/32} & 0/32 & 0/32 & \textbf{20/32} & 16/32 & 0/32 & $+37.5$ & $+37.5$ \\
Clothes stand & Train & 24 & \textbf{16/32} & 0/32 & 0/32 & \textbf{21/32} & 17/32 & 0/32 & $+50.0$ & $+50.0$ \\
\midrule
Clothes stand & Held-out & 9 & 0/8 & 0/8 & 0/8 & 0/8 & 1/8 & 0/8 & $0.0$ & $0.0$ \\
Clothes stand & Held-out & 12 & \textbf{2/8} & 0/8 & 0/8 & 1/8 & 3/8 & 0/8 & $+25.0$ & $+25.0$ \\
Clothes stand & Held-out & 18 & \textbf{2/8} & 0/8 & 0/8 & 1/8 & 3/8 & 0/8 & $+25.0$ & $+25.0$ \\
Clothes stand & Held-out & 24 & \textbf{6/8} & 0/8 & 0/8 & \textbf{5/8} & 1/8 & 0/8 & $+75.0$ & $+75.0$ \\
\bottomrule
\end{tabular}}
\end{table*}

\subsection{Sample Efficiency and Imagination-Horizon Sweep}
\label{sec:supp-add-efficiency}

\begin{figure*}[t]
  \centering
  \includegraphics[width=0.85\textwidth]{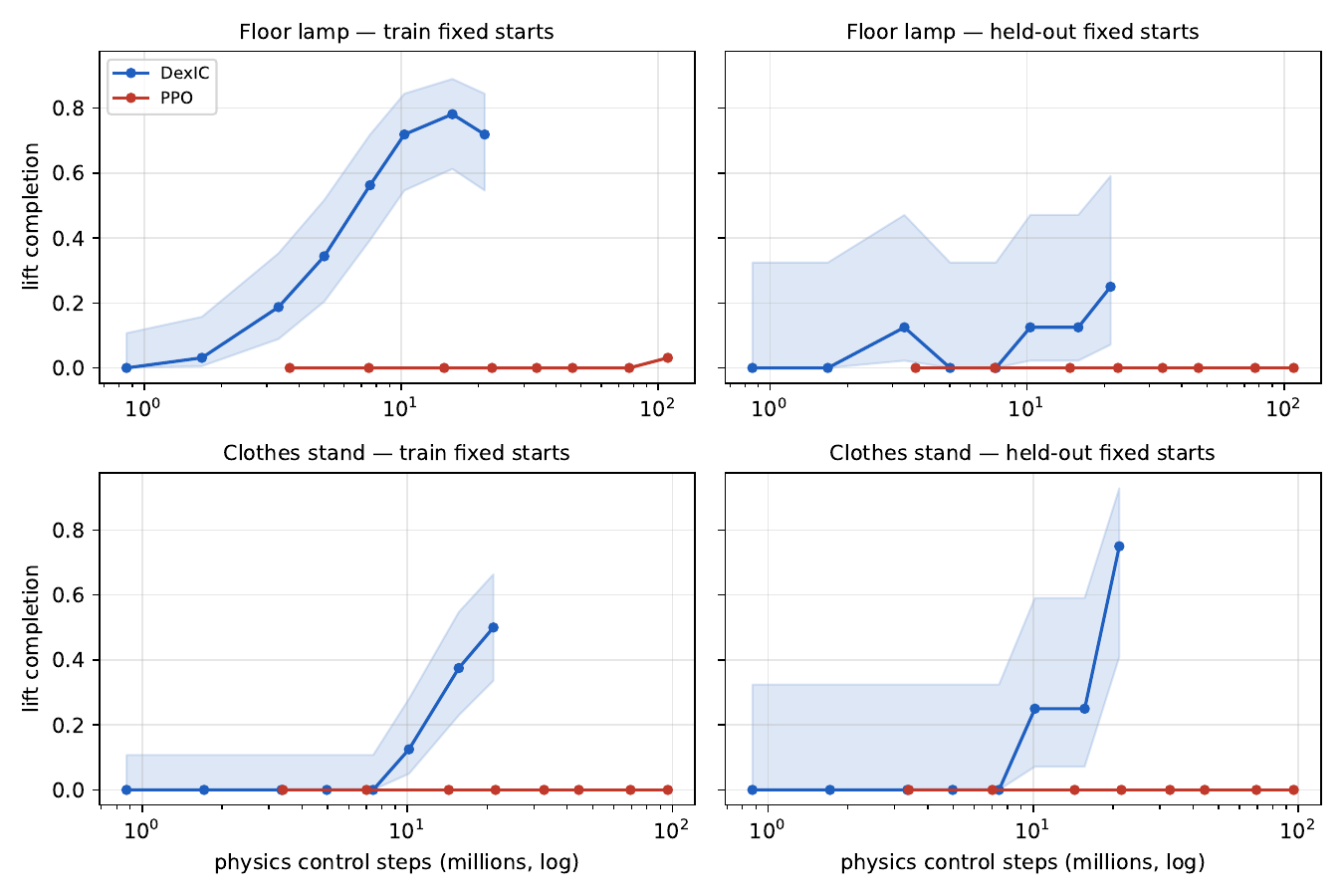}
  \caption{\textbf{Lift completion versus physics control steps (\ours vs.\ PPO).} Four seeds per method; the shaded band denotes the Wilson 95\% confidence interval of \ours. The horizontal axis counts simulated control steps only.}
  \label{fig:supp-add-efficiency}
\end{figure*}

\paragraph{Sample efficiency against PPO}
To quantify simulation sample efficiency beyond a single wall-clock checkpoint, Table~\ref{tab:supp-add-efficiency} and Fig.~\ref{fig:supp-add-efficiency} track lift completion as a function of simulated physics control steps across four paired seeds for \ours and model-free PPO. Differentiating through the coupled world model yields rapid early progress and consistently higher lift completion at matched simulation budgets.

\begin{table*}[t]
\centering
\scriptsize
\setlength{\tabcolsep}{6pt}
\caption{\textbf{Sample efficiency comparison (\ours vs.\ PPO)} under the lift/task metric of Main Paper Table~3 (4 seeds each, fixed starts; 8 training and 2 held-out clips per seed). Identical robot, references, rewards, and observations. Sim steps count physics control steps only (in millions, mean over seeds).}
\label{tab:supp-add-efficiency}
\begin{tabular}{llr cc cc rr}
\toprule
Object & Split & Hours & \multicolumn{2}{c}{Lift completion ($\uparrow$)} & \multicolumn{2}{c}{Task completion ($\uparrow$)} & \multicolumn{2}{c}{Sim steps (M)} \\
\cmidrule(lr){4-5} \cmidrule(lr){6-7} \cmidrule(lr){8-9}
 & & & \ours & PPO & \ours & PPO & \ours & PPO \\
\midrule
Floor lamp & Train & 4 & \textbf{6/32} & 0/32 & \textbf{2/32} & 0/32 & 3.3 & 14.7 \\
Floor lamp & Train & 9 & \textbf{18/32} & 0/32 & \textbf{12/32} & 0/32 & 7.6 & 33.7 \\
Floor lamp & Train & 12 & \textbf{23/32} & 0/32 & \textbf{12/32} & 0/32 & 10.3 & 46.4 \\
Floor lamp & Train & 18 & \textbf{25/32} & 0/32 & \textbf{19/32} & 0/32 & 15.8 & 77.1 \\
Floor lamp & Train & 24 & \textbf{23/32} & 1/32 & \textbf{23/32} & 0/32 & 21.1 & 109.0 \\
\midrule
Floor lamp & Held-out & 4 & \textbf{1/8} & 0/8 & 0/8 & 0/8 & 3.3 & 14.7 \\
Floor lamp & Held-out & 9 & 0/8 & 0/8 & 0/8 & 0/8 & 7.6 & 33.7 \\
Floor lamp & Held-out & 12 & \textbf{1/8} & 0/8 & 0/8 & 0/8 & 10.3 & 46.4 \\
Floor lamp & Held-out & 18 & \textbf{1/8} & 0/8 & 0/8 & 0/8 & 15.8 & 77.1 \\
Floor lamp & Held-out & 24 & \textbf{2/8} & 0/8 & 0/8 & 0/8 & 21.1 & 109.0 \\
\midrule
Clothes stand & Train & 4 & 0/32 & 0/32 & 0/32 & 0/32 & 3.4 & 14.3 \\
Clothes stand & Train & 9 & 0/32 & 0/32 & 0/32 & 0/32 & 7.4 & 32.8 \\
Clothes stand & Train & 12 & \textbf{4/32} & 0/32 & \textbf{3/32} & 0/32 & 10.1 & 44.3 \\
Clothes stand & Train & 18 & \textbf{12/32} & 0/32 & \textbf{20/32} & 0/32 & 15.6 & 69.5 \\
Clothes stand & Train & 24 & \textbf{16/32} & 0/32 & \textbf{21/32} & 0/32 & 21.1 & 96.1 \\
\midrule
Clothes stand & Held-out & 4 & 0/8 & 0/8 & 0/8 & 0/8 & 3.4 & 14.3 \\
Clothes stand & Held-out & 9 & 0/8 & 0/8 & 0/8 & 0/8 & 7.4 & 32.8 \\
Clothes stand & Held-out & 12 & \textbf{2/8} & 0/8 & \textbf{1/8} & 0/8 & 10.1 & 44.3 \\
Clothes stand & Held-out & 18 & \textbf{2/8} & 0/8 & \textbf{1/8} & 0/8 & 15.6 & 69.5 \\
Clothes stand & Held-out & 24 & \textbf{6/8} & 0/8 & \textbf{5/8} & 0/8 & 21.1 & 96.1 \\
\bottomrule
\end{tabular}
\end{table*}

\paragraph{Imagination-horizon sweep}
Main Paper Sec.~4.6 discusses the short-horizon policy-gradient window ($L \le 16$ steps) used to bound multi-step contact error in the primary benchmark; here, Table~\ref{tab:supp-add-horizon} sweeps extended rollout lengths $H \in \{16, 32, 64, 128\}$ on the H2 clothes-stand task (fixed starts), where $H{=}32$ serves as the sweep default. Overly short horizons ($H{=}16$) fail to propagate contact gradients far enough back into the approach phase ($0/8$ at 12\,h), whereas overly long horizons ($H{=}128$) accumulate multi-step rigid-contact prediction error and similarly fail ($0/8$). Intermediate horizons ($H{=}32$ and $H{=}64$) achieve the best trade-off, reaching $5/16$ training and $1/4$ held-out lifts at 12\,h for $H{=}32$.

\subsection{Robot Self-Collision Analysis}
\label{sec:supp-add-selfcol}

As noted in Sec.~\ref{sec:supp-grasp}, the standard H2 simulation asset filters robot--robot self-collision pairs while simulating all hand--object and ground contacts normally, meaning the main grasp audit bounds hand--object penetration only. To assess the impact of explicit self-collision handling, we enable hand--hand, finger--finger, and hand--forearm self-collision pairs, incorporate a reset-pose projection and collision-crossing safeguard, and retrain paired seeds across four object categories.

Table~\ref{tab:supp-add-selfcol} reports the 48-hour freeze point across 320 episodes per setting (4 objects $\times$ 2 seeds $\times$ 40 starts). Enabling self-collision reduces intra-hand P99 finger interpenetration from $22.04$\,mm to $0.07$\,mm ($0.00\%$ of substeps $>5$\,mm) and cross-hand P99 penetration from $45.33$\,mm to $0.03$\,mm ($0.01\%$ $>5$\,mm), while strict task completions improve from $53/320$ to $123/320$. 

\begin{table*}[t]
\centering
\small
\caption{\textbf{Robot self-collision analysis on H2 at 48 effective hours} (4 objects $\times$ 2 seeds $\times$ 40 starts = 320 episodes per setting). Penetration denotes 200\,Hz convex-hull depth (P99 in mm and fraction of substeps exceeding 5\,mm).}
\label{tab:supp-add-selfcol}
\begin{tabular}{lrrrrrr}
\toprule
Self-collision & Strict ($\uparrow$) & Grade A ($\uparrow$) & Grade B & Grade C & Same-hand P99 / $>$5\,mm & Cross-hand P99 / $>$5\,mm \\
\midrule
Filtered & 53/320 & 0 & 211 & 109 & 22.04\,mm / 97.89\% & 45.33\,mm / 27.05\% \\
Enabled& \textbf{123/320} & \textbf{44} & 185 & 91 & \textbf{0.07\,mm / 0.00\%} & \textbf{0.03\,mm / 0.01\%} \\
\bottomrule
\end{tabular}
\end{table*}

\begin{table}[t]
\centering
\scriptsize
\setlength{\tabcolsep}{5pt}
\caption{\textbf{Imagination-horizon sweep on the H2 clothes-stand task} (fixed starts; lift / task completion). $H{=}32$ is the default; at 12\,h one seed is pending for $H{=}16$ and $H{=}128$.}
\label{tab:supp-add-horizon}
\begin{tabular}{rrr cc cc}
\toprule
$H$ & Hours & Seeds & \multicolumn{2}{c}{Train} & \multicolumn{2}{c}{Held-out} \\
\cmidrule(lr){4-5} \cmidrule(lr){6-7}
 & & & Lift & Task & Lift & Task \\
\midrule
16 & 6 & 2 & 0/16 & 0/16 & 0/4 & 0/4 \\
16 & 12 & 1 & 0/8 & 0/8 & 0/2 & 0/2 \\
\midrule
\textbf{32} & 6 & 2 & 0/16 & 0/16 & 0/4 & 0/4 \\
\textbf{32} & 12 & 2 & \textbf{5/16} & \textbf{4/16} & \textbf{1/4} & \textbf{1/4} \\
\midrule
64 & 6 & 2 & 0/16 & 0/16 & 0/4 & 0/4 \\
64 & 12 & 2 & 2/16 & 3/16 & 1/4 & 1/4 \\
\midrule
128 & 6 & 2 & 0/16 & 0/16 & 0/4 & 0/4 \\
128 & 12 & 1 & 0/8 & 0/8 & 0/2 & 0/2 \\
\bottomrule
\end{tabular}
\end{table}

\subsection{Planner Comparison and Perturbation Robustness}
\label{sec:supp-add-planner}

\paragraph{Comparison against a dynamic geometric planner}
To isolate the planning contribution of GPT beyond static execution orders, Table~\ref{tab:supp-add-planner} compares Fixed order, GPT-authored scripts, and a geometry-aware dynamic re-planner (GEO) that shares identical scene queries, executor APIs, and stage-boundary validators with GPT (all boundary adaptations execute locally without additional online LLM queries, matching Main Paper Sec.~3.5). Each trial perturbs the robot root pose, object positions ($\pm 5$\,cm), and simulator seed. Across the four long-distance layouts (\texttt{far0}/\texttt{far1}), GPT-authored scripts maintain strong perturbed completion rates of $18/30$--$28/30$ ($60.0\%$--$93.3\%$), consistent with the unperturbed $9/10$--$10/10$ results in Main Paper Table~\ref{tab:longrange}. Overall, GPT and GEO achieve comparable performance and both substantially outperform fixed-order execution on five- and six-box tasks ($27/30$ and $23/30$ vs.\ $3/30$ and $0/30$), confirming that GPT synthesizes executable, verifiable programs matching a hand-engineered dynamic geometric planner directly from task descriptions.

\begin{table}[t]
\centering
\scriptsize
\caption{\textbf{Planner comparison under per-trial perturbations} (root pose noise, object position $\pm 5$\,cm, simulator seed; 30 paired trials per cell). Entries show successes / trials with Wilson 95\% CI (\%). GEO is a geometry-aware dynamic re-planner sharing identical scene information, executor queries, and validators with GPT.}
\label{tab:supp-add-planner}
\resizebox{\linewidth}{!}{\begin{tabular}{llll}
\toprule
Task & Fixed order ($\uparrow$) & GPT ($\uparrow$) & GEO ($\uparrow$) \\
\midrule
CY/random2 & 0/30 [0.0, 11.4] & 0/30 [0.0, 11.4] & 0/30 [0.0, 11.4] \\
CY/random3 & 0/30 [0.0, 11.4] & 0/30 [0.0, 11.4] & 0/30 [0.0, 11.4] \\
CT/scatter0 & 0/30 [0.0, 11.4] & 0/30 [0.0, 11.4] & 0/30 [0.0, 11.4] \\
CT/scatter1 & \textbf{23/30} [59.1, 88.2] & 0/30 [0.0, 11.4] & 0/30 [0.0, 11.4] \\
CT/scatter2 & 20/30 [48.8, 80.8] & \textbf{29/30} [83.3, 99.4] & \textbf{29/30} [83.3, 99.4] \\
CT/scatter3 & 26/30 [70.3, 94.7] & \textbf{27/30} [74.4, 96.5] & \textbf{27/30} [74.4, 96.5] \\
CT/scatter4 & \textbf{26/30} [70.3, 94.7] & 3/30 [3.5, 25.6] & 3/30 [3.5, 25.6] \\
CT/count5 & 3/30 [3.5, 25.6] & \textbf{27/30} [74.4, 96.5] & \textbf{27/30} [74.4, 96.5] \\
CT/count6 & 0/30 [0.0, 11.4] & 23/30 [59.1, 88.2] & \textbf{27/30} [74.4, 96.5] \\
\midrule
G1/far0 & 28/30 [78.7, 98.2] & 28/30 [78.7, 98.2] & 28/30 [78.7, 98.2] \\
G1/far1 & \textbf{25/30} [66.4, 92.7] & \textbf{25/30} [66.4, 92.7] & 23/30 [59.1, 88.2] \\
G1/chain5 & 18/30 [42.3, 75.4] & 18/30 [42.3, 75.4] & 18/30 [42.3, 75.4] \\
G1/chain6 & 17/30 [39.2, 72.6] & 17/30 [39.2, 72.6] & 17/30 [39.2, 72.6] \\
\midrule
H2/far0 & 21/30 [52.1, 83.3] & 21/30 [52.1, 83.3] & 21/30 [52.1, 83.3] \\
H2/far1 & 18/30 [42.3, 75.4] & 18/30 [42.3, 75.4] & 18/30 [42.3, 75.4] \\
H2/chain5 & 12/30 [24.6, 57.7] & 12/30 [24.6, 57.7] & 12/30 [24.6, 57.7] \\
H2/chain6 & 10/30 [19.2, 51.2] & 10/30 [19.2, 51.2] & 10/30 [19.2, 51.2] \\
\bottomrule
\end{tabular}}
\end{table}

\paragraph{Perturbation robustness}
To verify that G1 composition results are not sensitive to nominal initial conditions, Table~\ref{tab:supp-add-randomness} re-evaluates composition variants under per-trial initial pose perturbations (30 trials per setting). The three-box L-shaped placement task from Main Paper Fig.~\ref{fig:g1_place_task} succeeds in $29/30$ perturbed trials ($96.7\%$). Conversely, dense six-box layouts (\texttt{count6}) drop from $30/30$ nominal to $0/30$ under open-loop replay of a static nominal plan, because $\pm 5$\,cm perturbations compound across sequential placements and trigger entry-precondition or clearance violations. Enabling local stage-boundary re-branching (Table~\ref{tab:supp-add-planner}, \texttt{CT/count6}) recovers performance to $23/30$ (GPT) and $27/30$ (GEO), demonstrating the necessity of closed-loop boundary feedback in cluttered multi-object chains.

\begin{table}[t]
\centering
\scriptsize
\caption{\textbf{G1 composition variants re-evaluated with per-trial perturbations.} ``Nominal'' denotes the original evaluation replaying one fixed initial condition 30 times; ``perturbed'' samples root pose, object position ($\pm 5$\,cm), and simulator seed per trial. Consistent with Main Paper Sec.~\ref{sec:method} (Sec.~3.5), no online LLM queries occur during execution: the GPT rows here replay static plans from the nominal run, whereas Table~\ref{tab:supp-add-planner} executes the full GPT-authored generator with local stage-boundary geometry queries and deterministic re-branching.}
\label{tab:supp-add-randomness}
\resizebox{\linewidth}{!}{\begin{tabular}{llrrl}
\toprule
Variant & Planner & Nominal & Perturbed & Rate [Wilson 95\% CI] \\
\midrule
fig3\_L & fixed & 30/30 & 29/30 & 96.7\% [83.3--99.4\%] \\
fig3\_L & control & -- & 5/5 & 100.0\% [56.6--100.0\%] \\
count2 & fixed & 30/30 & 28/30 & 93.3\% [78.7--98.2\%] \\
count2 & gpt & 30/30 & 28/30 & 93.3\% [78.7--98.2\%] \\
count4 & fixed & 0/30 & 2/30 & 6.7\% [1.8--21.3\%] \\
count4 & gpt & 17/30 & 12/30 & 40.0\% [24.6--57.7\%] \\
count5 & fixed & 0/30 & 3/30 & 10.0\% [3.5--25.6\%] \\
count5 & gpt & 15/30 & 13/30 & 43.3\% [27.4--60.8\%] \\
count6 & fixed & 30/30 & 0/30 & 0.0\% [0.0--11.4\%] \\
count6 & gpt & 30/30 & 0/30 & 0.0\% [0.0--11.4\%] \\
line & fixed & 30/30 & 28/30 & 93.3\% [78.7--98.2\%] \\
line & gpt & 30/30 & 28/30 & 93.3\% [78.7--98.2\%] \\
U & fixed & 0/30 & 0/30 & 0.0\% [0.0--11.4\%] \\
U & gpt & 0/30 & 0/30 & 0.0\% [0.0--11.4\%] \\
Z & fixed & 0/30 & 0/30 & 0.0\% [0.0--11.4\%] \\
Z & gpt & 0/30 & 0/30 & 0.0\% [0.0--11.4\%] \\
arc & fixed & 30/30 & 27/30 & 90.0\% [74.4--96.5\%] \\
arc & gpt & 30/30 & 27/30 & 90.0\% [74.4--96.5\%] \\
scatter0 & fixed & 0/30 & 0/30 & 0.0\% [0.0--11.4\%] \\
scatter0 & gpt & 15/30 & 12/30 & 40.0\% [24.6--57.7\%] \\
scatter1 & fixed & 30/30 & 23/30 & 76.7\% [59.1--88.2\%] \\
scatter1 & gpt & 30/30 & 23/30 & 76.7\% [59.1--88.2\%] \\
scatter2 & fixed & 30/30 & 20/30 & 66.7\% [48.8--80.8\%] \\
scatter2 & gpt & 30/30 & 20/30 & 66.7\% [48.8--80.8\%] \\
scatter3 & fixed & 30/30 & 26/30 & 86.7\% [70.3--94.7\%] \\
scatter3 & gpt & 30/30 & 26/30 & 86.7\% [70.3--94.7\%] \\
scatter4 & fixed & 30/30 & 26/30 & 86.7\% [70.3--94.7\%] \\
scatter4 & gpt & 30/30 & 26/30 & 86.7\% [70.3--94.7\%] \\
distance0.7 & fixed & 0/30 & 0/30 & 0.0\% [0.0--11.4\%] \\
distance0.7 & gpt & 0/30 & 0/30 & 0.0\% [0.0--11.4\%] \\
distance1.5 & fixed & 30/30 & 28/30 & 93.3\% [78.7--98.2\%] \\
distance1.5 & gpt & 30/30 & 28/30 & 93.3\% [78.7--98.2\%] \\
distance2 & fixed & 30/30 & 28/30 & 93.3\% [78.7--98.2\%] \\
distance2 & gpt & 30/30 & 28/30 & 93.3\% [78.7--98.2\%] \\
yaw-90 & fixed & 0/30 & 0/30 & 0.0\% [0.0--11.4\%] \\
yaw-90 & gpt & 10/30 & 9/30 & 30.0\% [16.7--47.9\%] \\
yaw-30 & fixed & 30/30 & 27/30 & 90.0\% [74.4--96.5\%] \\
yaw-30 & gpt & 30/30 & 27/30 & 90.0\% [74.4--96.5\%] \\
yaw+30 & fixed & 30/30 & 28/30 & 93.3\% [78.7--98.2\%] \\
yaw+30 & gpt & 30/30 & 28/30 & 93.3\% [78.7--98.2\%] \\
yaw+90 & fixed & 30/30 & 29/30 & 96.7\% [83.3--99.4\%] \\
yaw+90 & gpt & 30/30 & 29/30 & 96.7\% [83.3--99.4\%] \\
color\_zones & fixed & 30/30 & 28/30 & 93.3\% [78.7--98.2\%] \\
color\_zones & gpt & 30/30 & 28/30 & 93.3\% [78.7--98.2\%] \\
box\_chair & fixed & 0/30 & 0/30 & 0.0\% [0.0--11.4\%] \\
box\_chair & gpt & 11/30 & 9/30 & 30.0\% [16.7--47.9\%] \\
box\_table & fixed & 0/30 & 0/30 & 0.0\% [0.0--11.4\%] \\
box\_table & gpt & 12/30 & 10/30 & 33.3\% [19.2--51.2\%] \\
\bottomrule
\end{tabular}}
\end{table}

\subsection{Training Splits and Held-Out Protocol Clarification}
\label{sec:supp-add-splits}

To clarify dataset scale and generalization boundaries across Main Paper Tables~\ref{tab:data_funnel} and~\ref{tab:multicategory}: Table~\ref{tab:data_funnel} reports the full 4,881 physically usable clips retained across the curated dataset, whereas Main Paper Table~\ref{tab:multicategory} trains single-category policies on category-specific subsets (eight training clips and two held-out clips per category for H2; matched category splits for G1). In all reported evaluations, \emph{held-out} denotes unseen motion clips (novel interaction trajectories and initial configurations) within the same semantic object category rather than unseen object categories.

\end{document}